%% file: DA_LLM_Paper.tex
\documentclass[11pt]{article}

\usepackage[margin=1in]{geometry}
\usepackage{booktabs}
\usepackage{array}
\usepackage{enumitem}
\usepackage{hyperref}
\usepackage{amsmath}
\usepackage{amssymb}
\usepackage{tabularx}
\usepackage{graphicx}
\usepackage{xcolor}
\usepackage{tikz}
\usetikzlibrary{shapes.geometric, arrows.meta, positioning, calc}
\usepackage[numbers,sort&compress]{natbib}
\usepackage[font=small,labelfont=bf]{caption}
\usepackage{listings}

\hypersetup{colorlinks=true, linkcolor=blue!50!black, citecolor=blue!50!black, urlcolor=blue!50!black}

\newcolumntype{Y}{>{\raggedright\arraybackslash}X}
\newcolumntype{Z}{>{\centering\arraybackslash}X}

\tikzset{
  decision/.style={rectangle, draw, thick, minimum width=2.2cm, minimum height=0.9cm, align=center, fill=blue!7},
  chance/.style={ellipse, draw, thick, minimum width=2.3cm, minimum height=0.9cm, align=center, fill=green!8, inner sep=2pt},
  hidden/.style={ellipse, draw, thick, dashed, minimum width=2.3cm, minimum height=0.9cm, align=center, fill=green!3, inner sep=2pt},
  value/.style={diamond, draw, thick, aspect=2.5, minimum width=2.6cm, align=center, fill=orange!12, inner sep=1pt},
  proc/.style={rectangle, draw, thick, rounded corners=3pt, minimum height=0.9cm, text width=3.2cm, align=center, fill=gray!8, inner sep=4pt},
  arr/.style={-{Stealth[length=2.4mm]}, thick},
  note/.style={font=\footnotesize, align=center},
}

\title{\Large How Large Language Models Can Autonomously Perform Decision Analysis\\
\large Where the Boundary Lies, on a Classical Influence Diagram}

\author{
Rakshitha Ireddi$^{1}$ \quad Yashwanth Devavarapu$^{2}$ \quad Ross D.\ Shachter$^{3}$\\[4pt]
\small $^{1}$Amazon, India \quad $^{2}$Barclays, India \quad $^{3}$Department of Management Science \& Engineering, Stanford University
}
\date{}

\begin{document}
\maketitle

\begin{abstract}
Can a large language model autonomously perform decision analysis correctly? We test seven models from four providers on the Oil Wildcatter influence diagram, a classical problem with a known correct answer. The answer depends on where the computation is done. \textbf{Computed in context}, narrow single-step tasks are reliable once a previously unrecognized structured-output defect is fixed (a reasoning field must precede the numeric answer), but integration across steps fails through several distinct mechanisms, and one representation can make a step numerically ill-conditioned. \textbf{Delegated to code}, the picture changes. Across the seven models, writing a program yields a fully correct top-down answer in 82\% of runs versus 39\% answering directly (60\% under a looser tolerance); given only a natural-language specification, the four strongest models wrote a correct solver passing 29 ground-truth tests in 20 of 20 attempts, and formulated four plain-English decision problems correctly in 128 of 128 runs. What remains are \emph{silent specification errors}: chiefly treating a sunk cost as decision-relevant (21 of 32 formulation runs for DeepSeek; GPT-4o's power-utility code applies the invalid shortcut in 3 of 5 attempts) and entering a positive predictive value where a sensitivity is required (GPT-4o, 0 of 8). We conclude that the boundary lies not in arithmetic but in specification and verification, and offer a design principle: the model determines what to compute, the code computes it, and checks must verify its correctness.
\end{abstract}

\section{Introduction}

Large language models are increasingly proposed as autonomous agents for multi-step analytical work, yet the claim is rarely tested in a domain with an unambiguous, independently computable answer. Decision analysis is such a domain. An influence diagram fully specifies a decision problem: its uncertain quantities and their probabilistic relationships, its decisions and the information available at each, and the value being maximized \citep{howard1984influence, shachter1986evaluating}. Given that specification, the optimal policy and the value of any piece of information follow exactly from Bayes' rule and backward induction, techniques taught to undergraduates. This makes decision analysis a rigorous testbed for a specific question: \emph{given a decision problem, how can a language model produce the correct analysis like a human analyst, without a person guiding it?}

The question has three parts that earlier evaluations tend to conflate. Can the model \emph{compute} the analysis itself, step by step? Can it \emph{author a program} that computes it? And can it first \emph{formulate} the problem, turning a plain-English description into the right model? We answer each on the same problem family and the same seven models, and we trace every failure to its cause rather than reporting accuracy alone.

The results overturn a simple framing in either direction. Models are not simply ``unable'' to do decision analysis, and they are not simply ``able''. What they can do depends on whether the computation happens in their own token stream or in an interpreter, and what fails when the computation is delegated is not arithmetic.

\subsection*{Contributions}

\begin{itemize}[leftmargin=*]
  \item \textbf{A schema defect that silently corrupts measured results.} A structured-output schema that declares a numeric answer before a free-text reasoning field forces the model to commit before it reasons. Reordering the fields alone turned scattered wrong answers into exact ones, on tasks with no multi-step arithmetic (\S\ref{sec:category1}).
  \item \textbf{A taxonomy of in-context failure.} Narrow tasks are reliable; integration across steps fails through distinct mechanisms (wrong-anchor marginalization, choice inconsistent with the model's own correct posterior, isolated errors); and a badly conditioned representation makes one step unrecoverable by prompting (\S\ref{sec:category2}--\ref{sec:category3}).
  \item \textbf{A conditioning analysis.} A closed-form relative condition number explains why certainty-equivalent inversion under power utility defeats every prompting fix at Oil Wildcatter's operating point ($\kappa\approx1.3\times10^{4}$ at $\gamma=1.75$); Appendix~\ref{app:conditioning} gives the derivation and an empirical check. The analogous exponential-utility hazard lies far outside this problem's range (\S\ref{sec:category3}).
  \item \textbf{Three delegation experiments.} Writing a program (39\% $\to$ 82\% strict), authoring the whole solver from a specification (20 of 20 for the four strongest models), and formulating problems from prose (128 of 128), together with an account of the remaining failures (\S\ref{sec:tooluse}--\ref{sec:formulation}).
  \item \textbf{Cross-family replication.} Every experiment except the relevance queries of Appendix~\ref{app:full-tables} is checked on OpenAI, Anthropic, Google and an open-weights model (\S\ref{sec:crossfamily}).
\end{itemize}

\section{Background}
\label{sec:background}

\subsection{Decision analysis and influence diagrams}
\label{sec:background-id}

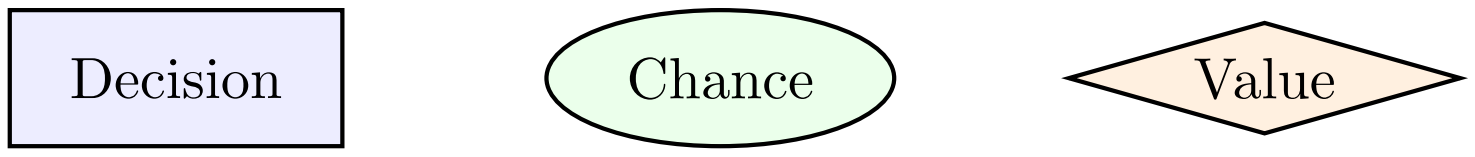
\begin{figure}[t]
\centering
\begin{tikzpicture}
  \node[decision] (d) at (0,0) {Decision};
  \node[chance] (c) at (3.6,0) {Chance};
  \node[value] (v) at (7.2,0) {Value};
\end{tikzpicture}
\caption{Node conventions used in every influence diagram in this paper.}
\label{fig:legend}
\end{figure}

An influence diagram \citep{howard1984influence} represents a decision problem as a directed acyclic graph with three node types (Figure~\ref{fig:legend}): \emph{decision} nodes (rectangles; actions under the decision maker's control), \emph{chance} nodes (ovals; uncertain quantities with conditional probability distributions), and a \emph{value} node (diamond; the objective being optimized). Arcs into a chance node denote probabilistic dependence, arcs into a decision node denote information available when that decision is made, and arcs into the value node denote functional dependence on attributes. \citet{shachter1986evaluating} gives an algorithm for evaluating such diagrams directly on the influence diagram, without first expanding to a decision tree.

Two further concepts recur. \textbf{Value of information} is the most a decision maker \emph{should} pay for an information source: the price at which the value of the decision problem with the information, net of that price, equals its value without it. It is a normative notion, not a description of what people do pay, and it holds for any utility function. It is defined for perfect information (EVPI) and for imperfect, sample information (EVSI). \textbf{Relevance and requisite information} \citep{shachter2013bayesball} can be analysed on the graph alone, by the Bayes-Ball algorithm, but only in one direction: the graph can show for certain which observed nodes can be ignored, and otherwise can say only that an observation \emph{might} be worth paying for. Whether it is depends on the probabilities and the value function as well as on the arcs. An observation is \emph{requisite} for a decision only if it might still bear on the value once the other available observations are known; the rest can be removed without changing the decision.

Utility theory extends the framework to decision makers who are not risk neutral \citep{pratt1964risk}. Throughout, $x$ is the gain (or loss) from the decision maker's current wealth $W$, so final wealth is $W+x$. Under \textbf{exponential (constant absolute risk aversion) utility}, $u(x)=1-e^{-x/R}$ for a risk tolerance $R>0$ (equivalently $1-e^{-\gamma x}$ for risk aversion $\gamma=1/R$), what is sometimes called the \emph{delta property} lets a constant cost be subtracted from a certainty equivalent after utility has been averaged and inverted; the order of composition does not matter, and current wealth $W$ has no effect. Linear (risk-neutral) utility, $u(x)=x$, is the limiting case as $R\to\infty$ ($\gamma\to0$), by l'H\^opital's rule. Under \textbf{power-log (constant relative risk aversion, CRRA) utility}, $u(x\mid W)=\frac{(1+x/W)^{1-\gamma}-1}{1-\gamma}$ (log utility at $\gamma=1$, equivalently $\ln(x+W)$ up to an additive constant), with wealth $W$ and risk aversion $\gamma$ fixed parameters and only the gain $x$ varying across outcomes; final wealth is $W+x$. Its risk tolerance, $(W+x)/\gamma$, is linear in $x$ and falls to zero as $x\to-W$, where utility falls to $-\infty$: a decision maker cannot lose all their wealth. Here the order does matter: a sunk cost must be included in $x$ \emph{before} utility is evaluated in every branch, unlike under exponential utility. Appendix~\ref{app:conditioning} discusses a numerical consequence of this family's definition.

\subsection{Language models as reasoning engines, and as code authors}

Large language models are next-token predictors \citep{brown2020language}; chain-of-thought prompting improves performance on tasks that benefit from an explicit intermediate trace \citep{wei2023chain}. Two lines of work matter for what follows. First, structured-output APIs return a typed object, but generation is sequential by field order within the schema, a fact whose consequences for numeric answers we document in \S\ref{sec:schema}. Second, models trained on code \citep{chen2021codex} can be used to \emph{delegate} computation: program-aided language models \citep{gao2023pal} and Program of Thoughts \citep{chen2023pot} have the model write a program whose execution supplies the answer, separating reasoning about \emph{what} to compute from the arithmetic of computing it. Our experiments bear directly on this separation for decision analysis: \S\ref{sec:tooluse} tests it on the questions where direct answers failed, and \S\ref{sec:vibecode} tests whether a model can author the entire solver.

\subsection{The gap this work addresses}

Evaluations of LLMs on structured reasoning usually report end-task accuracy without asking \emph{why} an answer was wrong: a genuine reasoning limit, an artifact of how the model was asked to respond, or a numerically unstable computation that would defeat a person using the same formula by hand. We make that decomposition explicit, in a domain where the correct answer is known exactly and independently of any model.

\section{Experimental Testbed}
\label{sec:testbed}

\subsection{The Oil Wildcatter problem}
\label{sec:oilwildcatter}

\begin{figure}[t]
\centering
\begin{tikzpicture}
  \node[chance] (oil) at (7.4,0) {Amount of Oil};
  \node[chance] (report) at (3.7,0) {Test Report};
  \node[decision] (drill) at (3.7,-2.3) {Drill?};
  \node[decision] (test) at (0,-4.4) {Test?};
  \node[value] (profit) at (7.4,-4.4) {Net Profit};
  \draw[arr] (test) -- (report);
  \draw[arr] (oil) -- (report);
  \draw[arr] (report) -- (drill);
  \draw[arr] (test) -- (drill);
  \draw[arr] (drill) -- (profit);
  \draw[arr] (oil) -- (profit);
  \draw[arr] (test) -- node[note, below]{sunk cost of testing} (profit);
\end{tikzpicture}
\caption{The Oil Wildcatter influence diagram (Phase A). The arc from Test? to Net Profit is the cost of testing, paid whatever is later decided: a sunk cost at the Drill? decision.}
\label{fig:oil}
\end{figure}
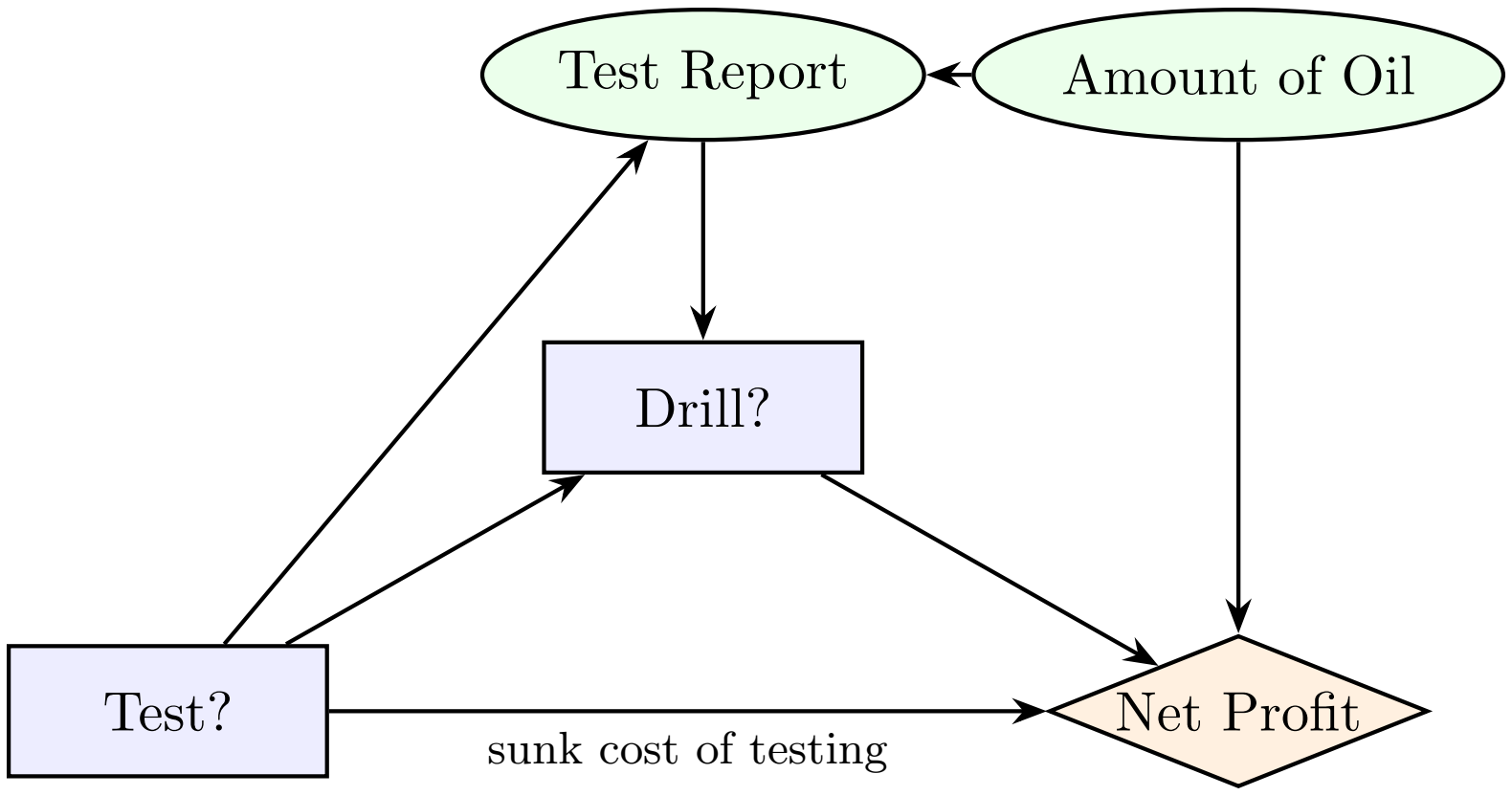

The primary testbed is the Oil Wildcatter problem \citep{raiffa1968decision,clemen2001making} (Figure~\ref{fig:oil}). A decision maker may first pay for a seismic \textsc{Test?}, which yields a noisy \textsc{Test Report} dependent on the unobserved \textsc{Amount of Oil} (Dry, Wet, or Soaking). They then decide \textsc{Drill?} and receive \textsc{Net Profit}, which depends on the decision, the realized state, the drilling cost, and the testing cost. With the prior and report accuracies used here, testing is worth \$7,200 (EVSI) against a \$7,000 cost: testing is barely optimal, so a model should perform the computation to determine the best policy.

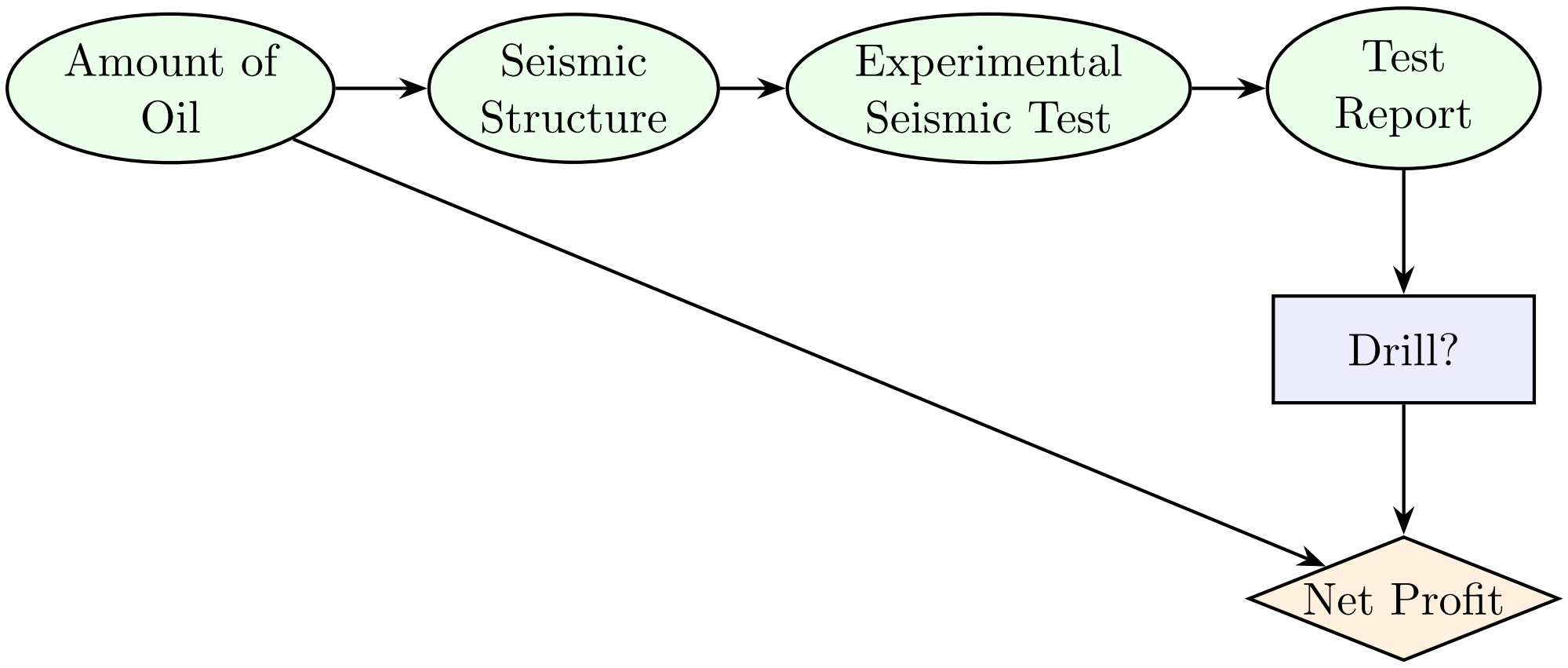
\begin{figure}[t]
\centering
\begin{tikzpicture}
  \node[chance] (oil) at (0,0) {Amount of\\Oil};
  \node[chance] (struct) at (3.4,0) {Seismic\\Structure};
  \node[chance] (exp) at (6.9,0) {Experimental\\Seismic Test};
  \node[chance] (report) at (10.4,0) {Test\\Report};
  \node[decision] (drill) at (10.4,-2.2) {Drill?};
  \node[value] (profit) at (10.4,-4.3) {Net Profit};
  \draw[arr] (oil) -- (struct);
  \draw[arr] (struct) -- (exp);
  \draw[arr] (exp) -- (report);
  \draw[arr] (report) -- (drill);
  \draw[arr] (drill) -- (profit);
  \draw[arr] (oil) -- (profit);
\end{tikzpicture}
\caption{Phase B. Skipping marginalization over the intermediate Seismic Structure and anchoring on the report directly is the \emph{wrong-anchor} failure (\S\ref{sec:category2}).}
\label{fig:phaseb}
\end{figure}

\textbf{Phase B} (Figure~\ref{fig:phaseb}) presents a probabilistic sequence. If the decision maker observes the \textsc{Experimental Seismic Test}, the model must marginalize over the \textsc{Seismic Structure} rather than treat the \textsc{Test Report} as a direct measurement of the \textsc{Amount of Oil}.

\subsection{Diagnostic diagrams}

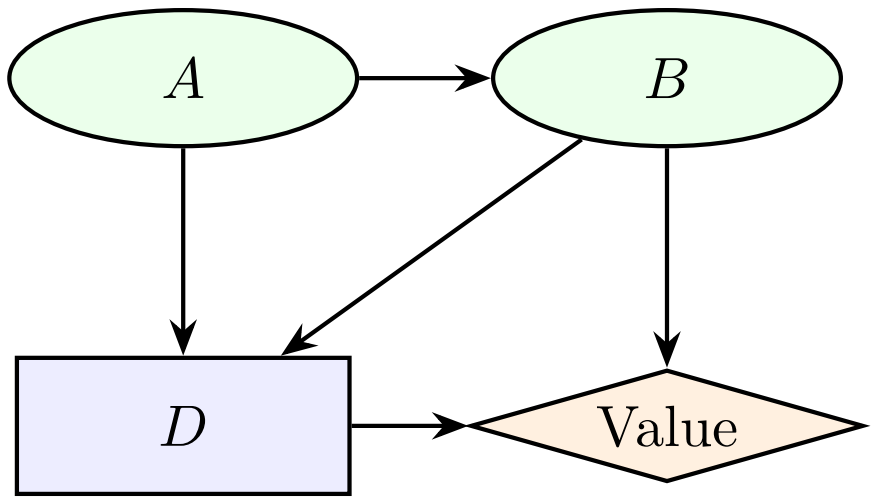
\begin{figure}[t]
\centering
\begin{tikzpicture}
  \node[chance] (a) at (0,0) {$A$};
  \node[chance] (b) at (3.2,0) {$B$};
  \node[decision] (d) at (0,-2.3) {$D$};
  \node[value] (v) at (3.2,-2.3) {Value};
  \draw[arr] (a) -- (b);
  \draw[arr] (a) -- (d);
  \draw[arr] (b) -- (d);
  \draw[arr] (b) -- (v);
  \draw[arr] (d) -- (v);
\end{tikzpicture}
\caption{The screening diagram. Because $D$ observes both $A$ and $B$, the value of clairvoyance on $A$ collapses to zero once $B$ is known.}
\label{fig:screening}
\end{figure}

The \textbf{screening diagram} (Figure~\ref{fig:screening}) isolates a relevance judgment. Once $B$ is known, clairvoyance on $A$ is worth exactly \$0; when $B$ is unknown it is worth \$22,000. \textbf{Active-trails} queries pose pure Bayes-Ball relevance questions (``might $X$ and $Y$ be dependent given evidence $Z$?'') determinable from the diagram alone, with no numbers required.

\subsection{Models and protocol}
\label{sec:models-protocol}

Seven models from four providers were run through one OpenRouter interface (Table~\ref{tab:models}). The three non-OpenAI models were added after an initial four-model study, each first verified to return schema-conforming structured output on this project's solvers. Every condition was repeated $N=8$ times independently, with sampling parameters at API defaults and no retry on a wrong answer, so that a systematic failure can be distinguished from sampling noise. The distinction is not optional: an apparent sign disagreement at $N=8$ failed to replicate at $N=16$ and is reported as a corrected finding (\S\ref{sec:category2}). Where we quote a rate, the denominator is the number of valid runs; a call that failed for infrastructure reasons (rate limits, credit limits) is retried or excluded, never scored as a model error.

\begin{table}[t]
\centering\small
\begin{tabularx}{\textwidth}{l l Y}
\toprule
Model & Provider & Identifier used \\
\midrule
GPT-4o & OpenAI & \texttt{openai/gpt-4o} \\
GPT-5.5 & OpenAI & \texttt{openai/gpt-5.5} \\
GPT-5.4 & OpenAI & \texttt{openai/gpt-5.4} \\
GPT-5.4-mini & OpenAI & \texttt{openai/gpt-5.4-mini} \\
Claude Sonnet 5 & Anthropic & \texttt{anthropic/claude-sonnet-5} \\
Gemini 2.5 Pro & Google & \texttt{google/gemini-2.5-pro} \\
DeepSeek v3.1 & DeepSeek (open weights) & \texttt{deepseek/deepseek-chat-v3.1} \\
\bottomrule
\end{tabularx}
\caption{The seven models tested, all reached through OpenRouter.}
\label{tab:models}
\end{table}

\section{Methods}
\label{sec:methods}

\subsection{The reasoning-field schema defect}
\label{sec:schema}

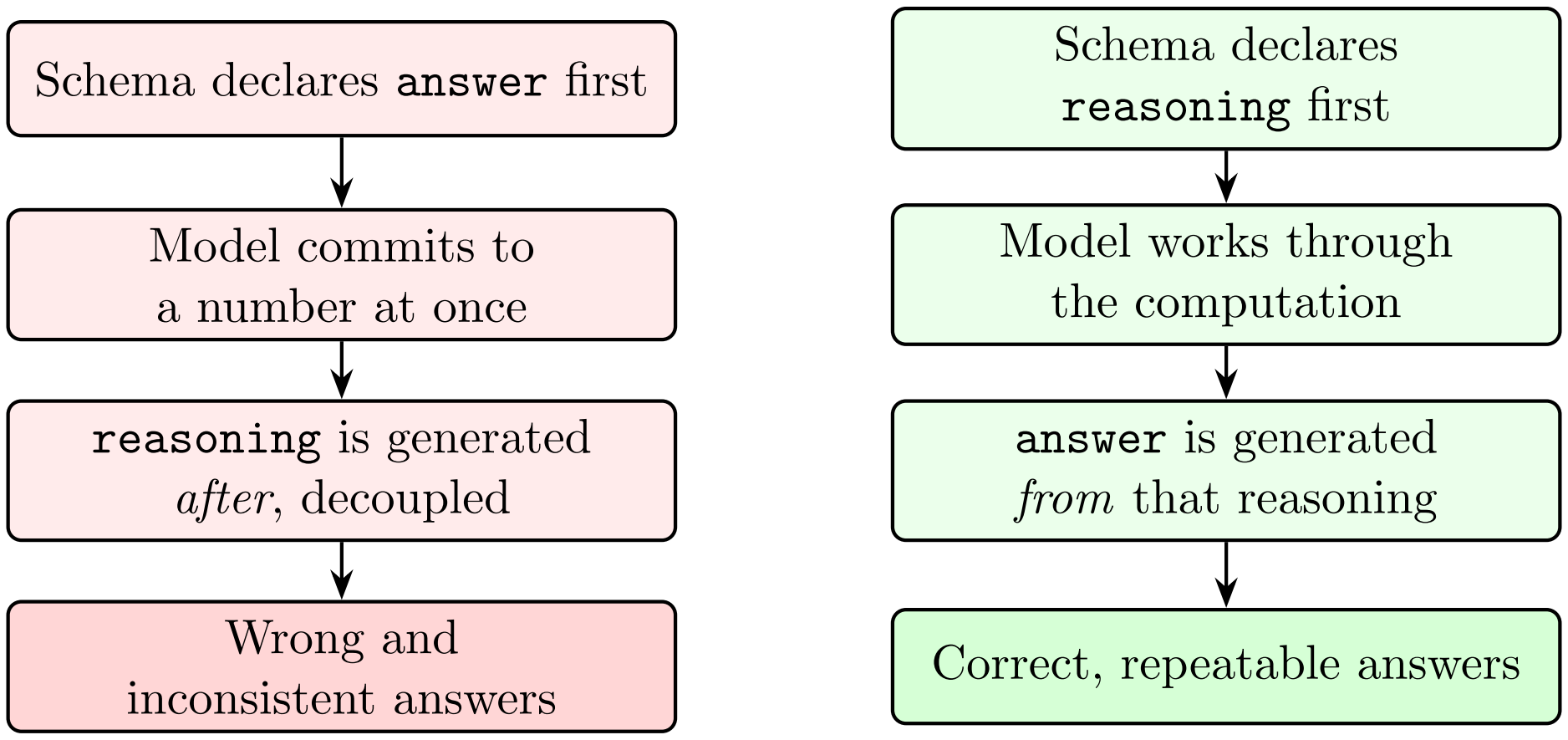
\begin{figure}[t]
\centering\hyphenpenalty=10000\relax
\begin{tikzpicture}[node distance=0.5cm]
  \tikzset{sb/.style={proc, text width=5.0cm}}
  \node[sb, fill=red!8] (b1) at (0,0) {Schema declares \texttt{answer} first};
  \node[sb, fill=red!8] (b2) at (0,-1.55) {Model commits to a number at once};
  \node[sb, fill=red!8] (b3) at (0,-3.1) {\texttt{reasoning} is generated \emph{after}, decoupled};
  \node[sb, fill=red!16] (b4) at (0,-4.65) {Wrong and inconsistent answers};
  \node[sb, fill=green!8] (g1) at (7.0,0) {Schema declares \texttt{reasoning} first};
  \node[sb, fill=green!8] (g2) at (7.0,-1.55) {Model works through the computation};
  \node[sb, fill=green!8] (g3) at (7.0,-3.1) {\texttt{answer} is generated \emph{from} that reasoning};
  \node[sb, fill=green!16] (g4) at (7.0,-4.65) {Correct, repeatable answers};
  \foreach \a/\b in {b1/b2, b2/b3, b3/b4, g1/g2, g2/g3, g3/g4} { \draw[arr] (\a) -- (\b); }
\end{tikzpicture}
\caption{The schema defect and its fix. Field order is not cosmetic: it decides whether an answer is derived from, or merely adjacent to, the model's reasoning.}
\label{fig:schemabug}
\end{figure}

Structured-output generation is sequential by field declaration order. A schema that declares a numeric answer before, or without, a free-text reasoning field forces the model to commit to an estimated value \emph{before} generating the reasoning that would derive it precisely, after which the reasoning is post-hoc rationalization of an already-fixed answer (Figure~\ref{fig:schemabug}). Appendix~\ref{app:schema} gives the exact before/after schemas. Every response schema in this project's infrastructure (nine modules) was audited and given \texttt{reasoning: str} as its first field.

\subsection{Decompose and aggregate versus a single call}
\label{sec:decompose}

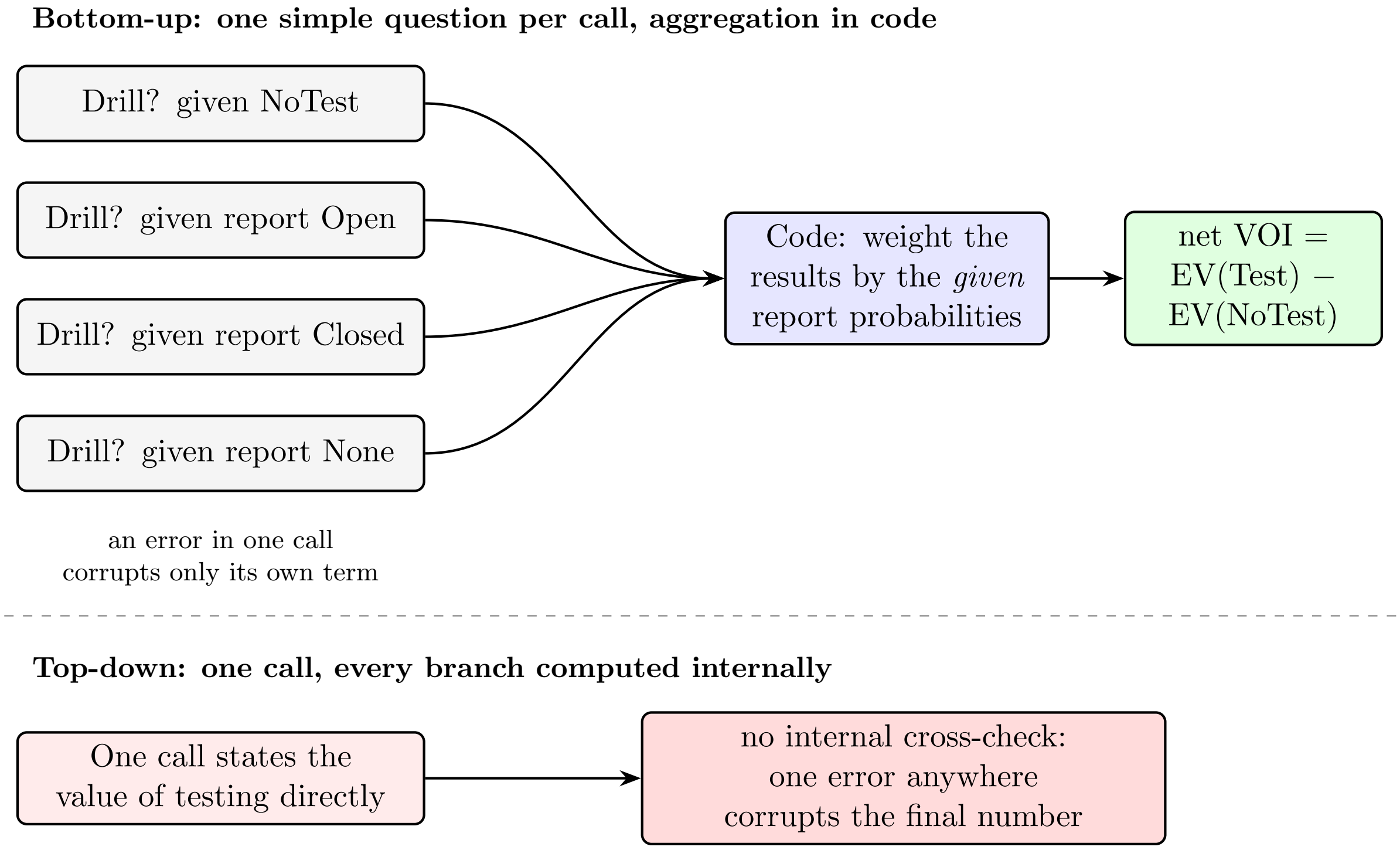
\begin{figure}[t]
\centering\hyphenpenalty=10000\relax
\begin{tikzpicture}[scale=0.94, transform shape]
  \node[font=\bfseries\small, anchor=west] at (-2.4,1.0) {Bottom-up: one simple question per call, aggregation in code};
  \foreach \i/\lab in {0/{Drill? given NoTest}, 1/{Drill? given report Open}, 2/{Drill? given report Closed}, 3/{Drill? given report None}} {
    \node[proc, text width=4.6cm] (c\i) at (0,-\i*1.4) {\lab};
  }
  \node[proc, fill=blue!10, text width=3.6cm] (agg) at (8.0,-2.1) {Code: weight the results by the \emph{given} report probabilities};
  \node[proc, fill=green!12, text width=2.8cm] (out) at (12.4,-2.1) {net VOI $=$ EV(Test) $-$ EV(NoTest)};
  \foreach \i in {0,1,2,3} { \draw[arr] (c\i.east) to[out=0, in=180] (agg.west); }
  \draw[arr] (agg) -- (out);
  \node[note, text width=4.8cm] at (0,-5.45) {an error in one call corrupts only its own term};
  \draw[dashed, gray] (-2.6,-6.15) -- (14.2,-6.15);
  \node[font=\bfseries\small, anchor=west] at (-2.4,-6.8) {Top-down: one call, every branch computed internally};
  \node[proc, fill=red!8, text width=4.6cm] (td) at (0,-8.1) {One call states the value of testing directly};
  \node[proc, fill=red!14, text width=6.0cm] (tdo) at (8.2,-8.1) {no internal cross-check: one error anywhere corrupts the final number};
  \draw[arr] (td) -- (tdo);
\end{tikzpicture}
\caption{Bottom-up decomposition confines an arithmetic error to the branch where it occurs; top-down integration has no internal cross-check.}
\label{fig:decompose}
\end{figure}

Once the schema is fixed, a multi-branch quantity such as the value of testing can be posed two ways (Figure~\ref{fig:decompose}). \emph{Bottom-up}: each branch (each possible report) is elicited as its own call, and the given branch probabilities are applied in code. \emph{Top-down}: a single call initiates the complete calculation.

\subsection{Tool use: program-aided answers}
\label{sec:method-tooluse}

To answer the objection that models fail only because they compute ``in their heads'', we re-ask the top-down Test? question (the route on which decomposition mattered) with one instruction appended: do not compute by hand; write a standard-library Python program that prints the answer. The program is executed in an isolated subprocess (30\,s timeout) and its printed numbers are scored against exact ground truth. Two tasks: expected value, and exponential utility at $R=\$250{,}000$. The matched baseline is the same original prompt answered directly, scored by the identical criterion ($|{\rm error}|<\$1$ on both values and the correct choice).

\subsection{Vibecoding a solver}
\label{sec:method-vibecode}

This experiment asks whether the hand-engineered decomposition could be replaced by having the model \emph{build the solver}. We give each model a natural-language specification (Appendix~\ref{app:spec}) that states the Oil Wildcatter problem with its numbers, the required functions with their signatures and return keys, and the mathematics of EMV, exponential and power utility, but shows no project code. The model returns one Python module. It is graded by this project's own ground-truth test suite (29 tests spanning the three solvers; the harness rewrites the suite's imports to point at the generated module and is itself validated by a reference solution that must score full marks and a deliberately broken one that must not).

Two protocol details are worth stating plainly. (i) The specification was revised twice after the first runs: we needed to include a helper function that checks whether a sunk cost can flip the Drill? decision (\texttt{scan\_sunk\_cost\_flip}), and we needed the solver's full-pipeline functions to return their result under both conditions being compared, \texttt{test} and \texttt{no\_test} -- the full value of the decision with and without the seismic test -- so the hidden tests could check them against each other directly; both had been omitted from the first specification. All reported results use the final specification (making the specification, in part, an API contract derived from the tests). (ii) Real vibecoding is interactive, so each generation is also run through a generic smoke test (import the module and call every required function once with example arguments); if execution raises an exception, the model gets \emph{one} follow-up turn containing only the traceback. The smoke test never reveals the hidden tests' assertions. Both the one-shot and post-repair scores are recorded. Each model is sampled $N=5$ times independently.

\subsection{The formulation task}
\label{sec:method-formulation}

Writing a solver presupposes that the problem has been formulated. To test that step in isolation we wrote four plain-English two-stage decision problems (Appendix~\ref{app:problems}), each with a trap and each seeded with details irrelevant to the decision: oil drilling (payoffs must be net of drilling cost); a medical test given as sensitivity and specificity (the likelihood table must be built); a product-launch survey that reports the positive predictive value, $P(\text{success}\mid\text{positive})$, plus the marginal rate of positive results (the sensitivity must be recovered with Bayes' rule; the correct answer is NoTest); and a manufacturing inspection given as ``1 in every 8'' whose informative signal identifies when \emph{not} to act. The model fills a fixed template (reasoning first): prior, likelihood table, act-payoffs, no-act payoff, test cost, two structural judgments (does the act decision observe the signal; should an already-paid test cost enter the act comparison) and the subset of listed variables that bear on the decision. State and signal names are supplied, so naming is not tested. Each run is scored on parameter fidelity and end to end: the extracted parameters are fed to an exact solver and the run passes only if the resulting Test?/NoTest? choice \emph{and} the value of information match ground truth ($N=8$ per model per problem).

\subsection{Conditioning of the certainty-equivalent inversion}
\label{sec:method-conditioning}

Rather than test an untestable hypothesis by more model calls, we analyze the inversion analytically and verify against the project's own functions. Let $\mathrm{CE}(u)$ be the certainty equivalent recovered from an expected utility $u$. The relative condition number $\kappa=\lvert u\,\mathrm{d}\mathrm{CE}/\mathrm{d}u\rvert/\lvert\mathrm{CE}\rvert$ is the factor by which a relative error in $u$ becomes a relative error in the answer. We use relative rather than absolute error because the two utility families live on different scales and an arithmetic error is relative in nature. Power utility can be written two ways for the same preferences (\S\ref{sec:background-id}). On absolute wealth, as this project's code does, $w=(u(1-\gamma)+1)^{1/(1-\gamma)}$ gives $\kappa_{\rm abs}=\lvert u\rvert\,w^{\gamma-1}$. As a function of the gain $x$ from current wealth $W$, $x=W\bigl((1+(1-\gamma)u)^{1/(1-\gamma)}-1\bigr)$ gives $\kappa_{\rm centred}=\lvert u\rvert\,W(1+x/W)^{\gamma}/\lvert x\rvert$, which tends to 1 as $x\to0$. For exponential utility, $x=-R\ln(1-u)$ gives $\kappa_{\rm exp}=(e^{t}-1)/t$ with $t=\mathrm{CE}/R$. All three closed forms are checked against finite differences, and the two power forms against each other (they must return the same certainty equivalent), in the test suite.

\section{Results}
\label{sec:results}

\newcommand{\pending}{\textcolor{red}{\textbf{[DRAFT: numbers below are provisional; final runs pending]}}}

\subsection{Category 1: narrow single-step tasks are reliable once the schema is fixed}
\label{sec:category1}

\begin{figure}[t]
\centering
\includegraphics[width=0.92\textwidth]{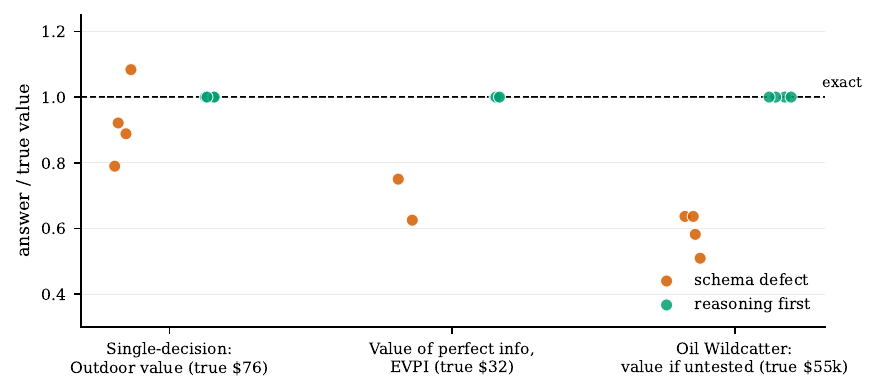}
\caption{Every answer before and after the reasoning-first schema fix, as a multiple of the true value (1.0 is exact). Same model, same prompt; only the field order changed.}
\label{fig:schema-defect}
\end{figure}

The clearest evidence is the schema defect itself (Figure~\ref{fig:schema-defect}, Table~\ref{tab:schemafix}). On tasks that require no aggregation across branches, adding a reasoning field \emph{before} the answer, with nothing else changed, turned scattered wrong answers into exact ones: the single-decision Outdoor value went from \$60, \$70, \$82.35, \$67.50 (true \$76.00) to \$76.00 in all four fresh calls; EVPI from \$20 and \$24 to \$32.00 (true \$32.00); Oil Wildcatter's value of not testing from \$28,000--\$35,000 to \$55,000 exactly. Raw completions show the mechanism directly rather than merely the outcome: on the screening task one model's free-text reasoning derived the correct \$22,000 in every inspected completion, while its numeric field, generated first, reported an unrelated \$18,000, \$0 or \$36,000.

\begin{table}[t]
\centering\small
\begin{tabularx}{\textwidth}{Y Y Y}
\toprule
Task (true value) & Before (schema defect) & After (reasoning first) \\
\midrule
Single-decision model, Outdoor value (\$76.00) & \$60.00, \$70.00, \$82.35, \$67.50 & \textbf{\$76.00, all 4 calls} \\
Value of perfect information, EVPI (\$32.00) & \$20.00, \$24.00 & \textbf{\$32.00, all 4 calls} \\
Oil Wildcatter, value if untested (\$55,000) & \$32,000, \$28,000, \$35,000, \$35,000 & \textbf{\$55,000, all 4 calls} \\
Screening, value of clairvoyance (\$22,000) & 0/8 correct & \textbf{6/6 correct} \\
\bottomrule
\end{tabularx}
\caption{Before/after evidence for the schema defect. Each row is a task requiring no cross-branch aggregation.}
\label{tab:schemafix}
\end{table}

Pure belief elicitation (the autocorrelated-weather and informative-prior experiments) was already stable before the fix: a single-shot subjective probability has no multi-step arithmetic for the defect to corrupt. The screening diagram (Appendix Table~\ref{tab:app-screening}) shows that the remaining failures are local rather than general. Most models score 8/8 on almost every cell. GPT-5.4-mini's one exception is a label-binding error: on the oil-framed, $B$-known cell its numeric answer is right 8/8 but its Yes/No label only 2/8, even though its own reasoning correctly concludes \$0. DeepSeek's is numeric: 3/8 on the oil-framed, $B$-unknown cell.

\textbf{Conclusion.} A meaningful share of this project's own earlier ``the model struggles with $X$'' findings, for any single-step $X$, measured a schema artifact, not a capability limit. The fix costs nothing and applies to any structured evaluation that mixes a justification with a derived answer.

\subsection{Category 2: integration across steps is unreliable, by several distinct mechanisms}
\label{sec:category2}

\begin{figure}[t]
\centering
\includegraphics[width=0.95\textwidth]{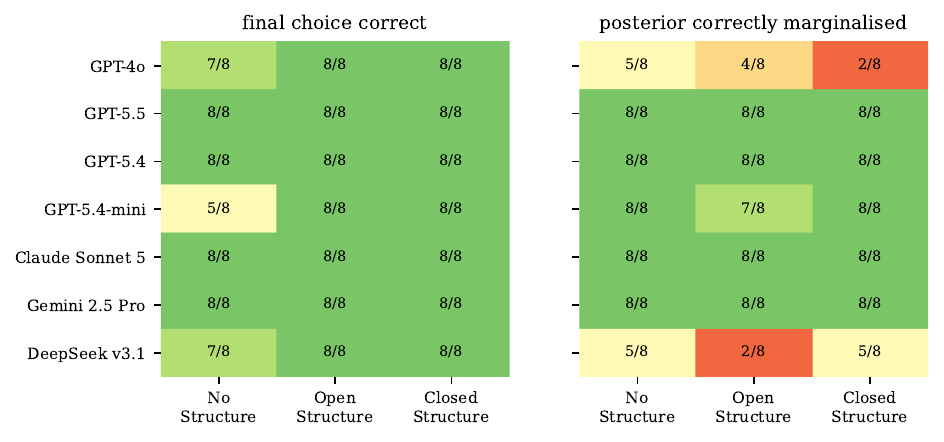}
\caption{Phase B, $N=8$ per cell. Left: the final Drill? choice was correct. Right: the posterior was correctly marginalized over the intermediate node. GPT-4o and DeepSeek reach right answers for wrong reasons; GPT-5.4-mini's failure is in the choice, not the posterior.}
\label{fig:phase-b}
\end{figure}

Even after the fix, three structurally different failures appear once a computation must combine more than one piece of information (Figure~\ref{fig:phase-b}).

\textbf{Wrong-anchor marginalization.} In Phase B, models sometimes treat the final noisy report as a direct measurement of the state of nature, skipping marginalization over the intermediate Seismic Structure: up to 3 of 8 of GPT-4o's Closed Structure runs.

\textbf{Self-inconsistent choice versus posterior.} GPT-5.4-mini's No-Structure posterior was correctly marginalized in all 8 of 8 calls ($P(\text{Dry})\approx0.749$, $P(\text{Wet})\approx0.193$, $P(\text{Soaking})\approx0.059$), yet the final decision flipped to the wrong choice (Drill) in 3 of those 8, with $EV(\text{Drill})\approx-\$17{,}450$ against $EV(\text{NoDrill})=\$0$: not a close call. The posterior was perfect; the downstream arithmetic was not.

\textbf{Abandoned or erroneous arithmetic.} One GPT-5.4-mini completion derived the correct posterior and the correct expected-value formula, then stopped before evaluating it and reported a disconnected number. Another worked the full computation but evaluated $0.75\cdot0.05+0.15\cdot0.25+0.05\cdot0.7$ as $0.125$ instead of $0.11$; correcting that single error moves the model's own $EV(\text{Drill})$ from $+\$37{,}079$ to $-\$17{,}605$, matching ground truth.

\textbf{Right label, wrong justification.} Across Phase B's three information states GPT-4o's choice was correct 23 of 24 times, but its posterior was correctly marginalized only 11 of 24: it reaches the right decision without its own reasoning supporting it. DeepSeek reproduces the signature almost exactly (23/24 and 12/24).

\textbf{Self-inconsistency is state-specific, not a background rate.} At the near-indifferent Test/No-Structure decision, GPT-4o's choice contradicted its own stated posterior in 4 of 8 calls, the single largest contributor to that cell's error. On Closed Structure, where Drill is favored by a wide margin, the same model was self-inconsistent in 0 of 8: a moderately wrong posterior there cannot flip the choice. In these two cells, at least, self-inconsistency dominated only where the decision was close to indifferent; two cells cannot establish that as a general rule.

\begin{figure}[t]
\centering
\includegraphics[width=0.95\textwidth]{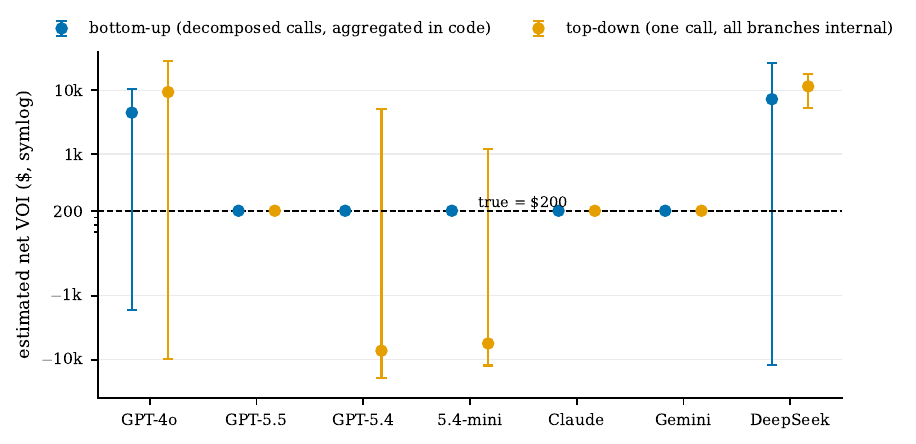}
\caption{Net value of testing estimated bottom-up and top-down (mean $\pm$ one standard deviation over $N=8$; symmetric-log axis). True value \$200. Bottom-up is exact for most models; top-down is unreliable for GPT-4o, GPT-5.4, GPT-5.4-mini and DeepSeek.}
\label{fig:voi}
\end{figure}

\textbf{Decomposition contains the damage.} The value-of-information reconciliation asks for the net value of testing (true \$200) by two routes (Figure~\ref{fig:voi}). Bottom-up, four independent calls aggregated in code gave \$200 with zero variance for GPT-5.4 and GPT-5.4-mini once the schema was fixed; top-down, one call asked for the aggregate, stayed unreliable for every model except GPT-5.5, Claude and Gemini. A raw GPT-5.4 completion shows why: every report probability, posterior and per-report value was derived correctly except one branch value written as \$20,363.64 where the correct \$57,272.73 was derived elsewhere in the same response; that one error flipped the recommendation. Decomposition does not make the model more accurate; it confines an error to the term where it occurred. (An earlier $N=8$ result in which two models appeared to disagree in \emph{sign} between routes did not replicate at $N=16$ and is reported as a corrected finding, not a standing one.)

\subsection{Category 3: a badly conditioned representation makes a step unrecoverable by prompting}
\label{sec:category3}

Certainty-equivalent inversion under power utility is ill-conditioned at Oil Wildcatter's operating point: the relative condition number is $\kappa\approx1.26\times10^{4}$ at $\gamma=1.75$, so a relative error of $10^{-4}$ in a model's expected-utility value, an error in the fifth digit, becomes a $126\%$ error in the wealth recovered. No wording can make a model's fifth digit exact, so this is not a prompting gap. Appendix~\ref{app:conditioning} derives this number, shows it depends on how the utility is written rather than on the decision problem, and reports a follow-up experiment testing that distinction directly against live model behavior.

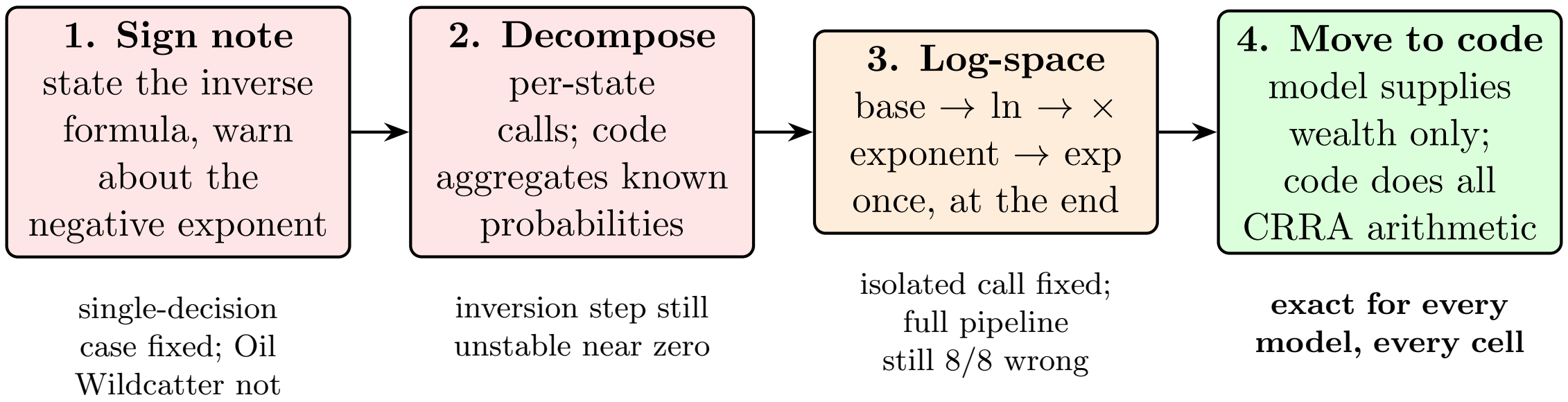
\begin{figure}[t]
\centering\hyphenpenalty=10000\relax
\begin{tikzpicture}[scale=0.94, transform shape]
  \node[proc, fill=red!10, text width=3.2cm] (s1) at (0,0) {\textbf{1. Sign note}\\ state the inverse formula, warn about the negative exponent};
  \node[proc, fill=red!10, text width=3.2cm] (s2) at (4.1,0) {\textbf{2. Decompose}\\ per-state calls; code aggregates known probabilities};
  \node[proc, fill=orange!14, text width=3.2cm] (s3) at (8.2,0) {\textbf{3. Log-space}\\ base $\to\ln\to\times$ exponent $\to\exp$ once, at the end};
  \node[proc, fill=green!14, text width=3.2cm] (s4) at (12.3,0) {\textbf{4. Move to code}\\ model supplies wealth only; code does all CRRA arithmetic};
  \draw[arr] (s1) -- (s2); \draw[arr] (s2) -- (s3); \draw[arr] (s3) -- (s4);
  \node[note, text width=3.2cm, below=0.25cm of s1] {single-decision case fixed; Oil Wildcatter not};
  \node[note, text width=3.2cm, below=0.25cm of s2] {inversion step still unstable near zero};
  \node[note, text width=3.2cm, below=0.25cm of s3] {isolated call fixed; full pipeline still 8/8 wrong};
  \node[note, text width=3.2cm, below=0.25cm of s4] {\textbf{exact for every model, every cell}};
\end{tikzpicture}
\caption{Four escalating interventions on the power-utility inversion. Only removing the ill-conditioned arithmetic from the model resolves it.}
\label{fig:escalation}
\end{figure}

Four escalating interventions were tried, each honestly reported (Figure~\ref{fig:escalation}). The sign note fixed the single-decision case but not Oil Wildcatter's aggregated computation. Decomposition into per-state calls left the isolated inversion unstable near zero (roughly 1 in 10--15 repeats wrong by orders of magnitude). A log-space rewrite fixed the isolated inversion completely (8/8 within \$400 of \$200,540.94) but the full pipeline at $\gamma=1.75$ still returned 8/8 wrong. Only removing the arithmetic from the model, so that it supplies wealth and code computes every utility and inversion with the ground-truth functions, was exact for every model and cell (Appendix Table~\ref{tab:app-arch}; 223 of 224 checks, the one miss being DeepSeek on the \$22 knife-edge). This is not evidence that models became more capable: it shows that sunk-cost recognition itself became reliable once the ill-conditioned step was taken away.

\subsection{Cross-family replication}
\label{sec:crossfamily}

The first four experiments were run on four OpenAI models. Claude Sonnet 5, Gemini 2.5 Pro and DeepSeek v3.1 were then run on the same experiments (Table~\ref{tab:profile}; per-cell detail in Appendix~\ref{app:full-tables}). Claude and Gemini reproduce the strongest OpenAI models: flawless on Phase B, exact on the architectural fix, and, like GPT-5.5, exact and zero-variance on the top-down VOI question. DeepSeek reproduces GPT-4o's failure signature rather than merely doing worse: on Phase B its choice accuracy (23/24) and marginalization accuracy (12/24) match GPT-4o's (23/24, 11/24), and its VOI estimates show the same large-variance-but-right-direction profile. None of the three-category structure is an artifact of testing one vendor's models. The relevance (Bayes-Ball) queries were also repeated on Claude and DeepSeek (Table~\ref{tab:app-activetrails}); These queries were not run on Gemini 2.5 Pro. Claude scored 82\% and 84\% on the abstract and Oil Wildcatter diagrams, and 21 of its 22 misses fall on three of the 16 queries: it answered 0 of 8 on the abstract queries $(X,A\mid A)$ and $(X,Y\mid A,B)$ and 3 of 8 on (Cost of Testing, Net Profit $\mid$ Test?), so it is consistently wrong on specific structures rather than erratic. DeepSeek scored 54\% and 66\%, and in 25 of its 128 runs gave the right label with a trail that does not justify it; Claude never did. Both are again in line with the earlier pattern: the stronger model fails on specific structures, the weaker one erratically.

\begin{table}[t]
\centering\small
\input{tables/tab_profile.tex}
\caption{Capability profile across the four earlier experiments. Screening: numeric value correct and Yes/No label correct out of 32 runs; Phase B: final choice and correct marginalization out of 24; Architectural: 32 runs per model, each the minimum over four checks.}
\label{tab:profile}
\end{table}

\subsection{Does letting the model write a program help?}
\label{sec:tooluse}

\begin{figure}[t]
\centering
\includegraphics[width=0.98\textwidth]{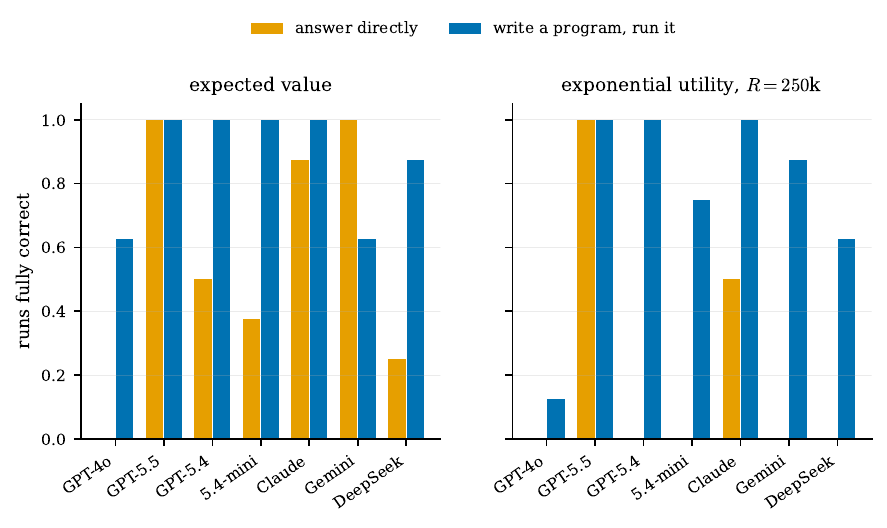}
\caption{Fraction of runs fully correct on the top-down Test? question, answering directly versus writing a program. The gain is concentrated in the models that failed directly.}
\label{fig:tooluse}
\end{figure}

The obvious objection to Categories 2 and 3 is that models fail because they compute ``in their heads''. On the top-down Test? question, where direct answers were unreliable, we asked each model instead to write a Python program whose execution supplies the answer (\S\ref{sec:method-tooluse}), and scored the printed numbers against exact ground truth (Table~\ref{tab:tooluse}, Figure~\ref{fig:tooluse}). \textbf{Writing a program more than doubled the strict success rate: 44 of 112 runs fully correct answering directly versus 92 of 112 writing a program} ($\pm\$1$ on both values and the right choice; 7 models, 2 tasks, $N=8$ each). The strict criterion favors the program route, because many direct answers are near-misses (Claude's and Gemini's wrong direct utility answers are within \$1--\$50 of \$26,325.25). Under a looser criterion (both values within 1\% of the truth, right choice), direct answering rises to 67 of 112 (60\%) and programs stay at 92 of 112 (82\%): a program's output is all-or-nothing, since the interpreter's arithmetic is exact.

\begin{table}[t]
\centering\small
\input{tables/tab_tooluse.tex}
\caption{Runs fully correct out of $N=8$ ($\pm\$1$ on both values and the right choice), answering directly versus writing a program that is executed. EV: expected value; utility: exponential utility at $R=\$250{,}000$.}
\label{tab:tooluse}
\end{table}

\textbf{Where it helps.} The gain is concentrated in the models that failed directly. GPT-5.4 went from 4/8 to 8/8 on expected value and from 0/8 to 8/8 on utility; GPT-5.4-mini from 3/8 to 8/8 and 0/8 to 6/8; DeepSeek from 2/8 to 7/8 and 0/8 to 5/8; Claude from 4/8 to 8/8 on utility. GPT-5.5 was already perfect both ways. This is the executing-code counterpart of the architectural fix of \S\ref{sec:category3}, and here the model wrote the code itself.

\textbf{Where it does not.} Program-writing made one result worse: Gemini's expected-value accuracy fell from 8/8 to 5/8, because three runs returned no parseable program output (no JSON line printed, or no code block), a formatting failure, not an arithmetic one. GPT-4o remained poor even with code (5/8 on expected value, 1/8 on utility).

\textbf{What the remaining program failures are.} Twenty of the 112 program runs fail: 10 produced no usable output and 10 ran and returned a wrong number. The wrong numbers are informative. Of the eight wrong programs on the utility task, four returned exactly \$19,325.25, which is the correct \$26,325.25 less a \emph{second} \$7,000: the cost of testing subtracted twice, once inside the branch computation and again at the end. One returned \$55,200, the risk-neutral answer, ignoring the utility function altogether. These programs are the models' own, and the interpreter executed exactly what was written, without error; what is wrong is \emph{what they compute}. The interpreter removes the arithmetic error but not the specification error, which is the same failure, double-counting a sunk cost, that recurs in the vibecoded solvers and in the formulation judgments below.

\subsection{Can a model build the solver? Vibecoding}
\label{sec:vibecode}

\begin{figure}[t]
\centering
\includegraphics[width=0.98\textwidth]{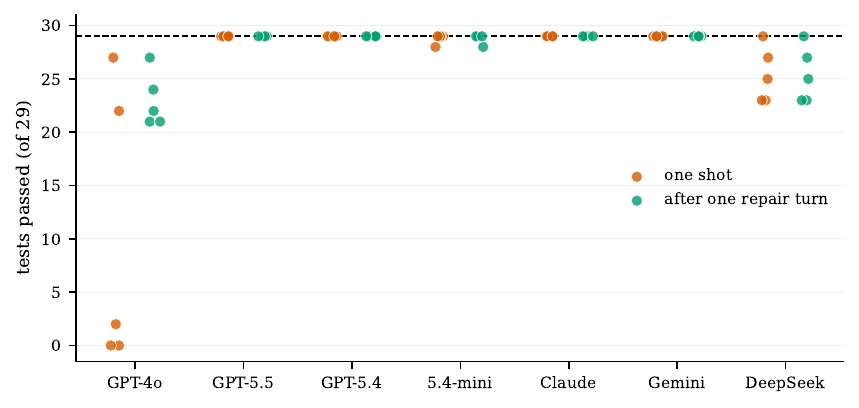}
\caption{Tests passed (of 29) per independent generation, one-shot versus after one repair turn. The strongest models sit on the dashed line (all 29); GPT-4o's one-shot runs start at 0--2 for the two that cannot import.}
\label{fig:vibecode}
\end{figure}

Each model was given only the natural-language specification of Appendix~\ref{app:spec} and asked for a solver module, graded against the project's 29 ground-truth tests (\S\ref{sec:method-vibecode}); every model produced five independent generations. \textbf{Twenty-five of the 35 generations (71\%) were perfect in one shot} (Table~\ref{tab:vibecode}, Figure~\ref{fig:vibecode}). The four strongest models (GPT-5.5, GPT-5.4, Claude Sonnet 5, Gemini 2.5 Pro) were perfect in all 20 of their generations. GPT-5.4-mini was perfect in 4 of 5, DeepSeek in 1 of 5, and GPT-4o in none.

This is a sharp contrast with the same models computing in context. The module they write contains the exponential-utility composition that top-down calls got wrong, and the power-utility inversion that defeated every prompting fix in the absolute-wealth form; the four strongest models wrote it correctly without any of the hand-engineering of \S\ref{sec:category3}. The difference is that the arithmetic is then executed by the interpreter, in double precision, and not produced token by token.

\begin{table}[t]
\centering\small
\input{tables/tab_vibecode.tex}
\caption{Vibecoding, $N=5$ independent generations per model, 29 ground-truth tests. ``Failed own smoke test'' counts generations whose module raised when imported and called once; those receive one repair turn showing only the traceback. Mean tests passed is shown before and after that turn.}
\label{tab:vibecode}
\end{table}

\textbf{A run-and-fix loop helps only where an error is visible.} Four generations failed their own smoke test, all GPT-4o's. A traceback-only repair turn lifted GPT-4o's mean from 10.2 to 23.0 tests passed (two modules that could not be imported at all became largely working) but converted \emph{none} of the 35 generations to perfect. It cannot help where the code runs cleanly: none of DeepSeek's errors are detected, because its code runs without raising an exception, so its repair turn is never triggered.

\textbf{What the remaining failures are} (Table~\ref{tab:vibecode-failures}). Of the 10 generations still imperfect after repair, 5 omit a return key that the specification explicitly required (3 of DeepSeek's, 2 of GPT-4o's), 2 crash when a function is called, and 3 return a wrong value. Two of these are instructive. First, in 3 of GPT-4o's 5 generations the power-utility solver reproduces the very shortcut the specification warned against: it subtracts the sunk cost from the certainty equivalent afterwards, the delta-property step valid for exponential utility but not for power utility. The test that detects this passes in all 30 generations from every other model. This is the paper's central subtlety, resurfacing in generated code. Second, one DeepSeek generation returned an expected value of sample information of \$35,000 where the correct value is \$7,200.

\begin{table}[t]
\centering\small
\input{tables/tab_vibecode_failures.tex}
\caption{Failure kind among the generations still imperfect \emph{after} the repair turn (so modules that could not be imported one-shot and were repaired count under whatever error remains).}
\label{tab:vibecode-failures}
\end{table}

\subsection{Can a model formulate the problem?}
\label{sec:formulation}

\begin{figure}[t]
\centering
\includegraphics[width=0.98\textwidth]{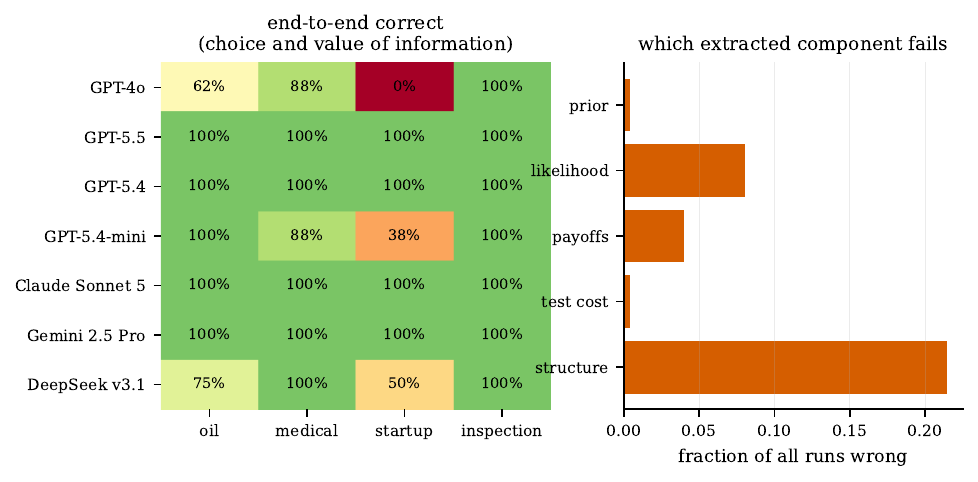}
\caption{Left: end-to-end formulation accuracy by model and problem. Right: fraction of all 224 runs in which each extracted component was wrong. Structural judgments (the sunk-cost and information-structure questions) fail most often.}
\label{fig:formulation}
\end{figure}

Writing a solver presupposes a formulated problem, so this step was tested separately (\S\ref{sec:method-formulation}; Appendix~\ref{app:problems}). \textbf{The four strongest models formulated all four problems correctly in all 128 runs}, end to end and on every extracted component (Table~\ref{tab:formulation}, Figure~\ref{fig:formulation}). That includes building a likelihood table from sensitivity and specificity, recovering the sensitivity from a reported positive predictive value with Bayes' rule, keeping the already-paid test cost out of the act-or-not comparison, and ignoring every planted distractor. The remaining three models fail in two specific ways.

\begin{table}[t]
\centering\small
\input{tables/tab_formulation.tex}
\caption{Runs whose extracted model, fed to an exact solver, gives the correct Test?/NoTest? choice and value of information ($N=8$ per cell, all 224 runs valid).}
\label{tab:formulation}
\end{table}

\textbf{Positive predictive value entered as a sensitivity.} 17 of the 18 likelihood-table errors occur on the start-up problem. The survey firm reports the positive predictive value, $P(\text{success}\mid\text{positive})=0.6$, together with the marginal rate of positive results, $0.4$, but the template asks for the sensitivity, $P(\text{positive}\mid\text{success})$, which Bayes' rule with the prior success rate of $0.3$ gives as $0.8$. GPT-4o used $0.6$ as the sensitivity in \emph{all 8 of 8} runs and so was correct end to end on 0 of 8; GPT-5.4-mini did the same in 4 of 8 (and wrote $0.171$ once), DeepSeek in 2 of 8. A model that copies the given number into the likelihood table has entered the wrong conditional probability, and so computes the wrong posterior. This separates the model tiers exactly.

\textbf{The sunk-cost judgment.} Asked whether an already-paid test cost should enter the act-or-not comparison, GPT-4o said yes in 14 of 32 runs and DeepSeek in 21 of 32 (66\%), against 3 of 32 for GPT-5.4-mini and 0 of 32 for the four strongest models. These are errors of stated principle, not of arithmetic: in many of these runs the extracted numbers are still right, so they pass the end-to-end check. It is the formulation-side counterpart of ``right label, wrong justification'' (\S\ref{sec:category2}), and it matters because a pipeline that trusted the stated structure would recompute the decision with the sunk cost included, which is precisely the error under power utility that \S\ref{sec:category3} and the vibecoding failures above show. Selecting the relevant variables from a list containing distractors was perfect for five models and 30 of 32 and 24 of 32 for GPT-4o and GPT-5.4-mini.

Two limits on this result. The template fixes the two-stage structure and supplies the state and signal names, so what is tested is parameter extraction and two structural judgments, not discovery of the influence diagram from scratch. And four problems, though each was built around a distinct trap, are a small sample of formulation difficulty.

\section{Discussion}
\label{sec:discussion}

\subsection{A conditional answer}

The question the paper opened with has no yes-or-no answer, but it has a precise conditional one. \emph{Computing in context}, a model cannot be trusted to integrate several sub-results, and, where a step is ill-conditioned in the representation used, cannot be trusted at all; neither limit yields to better prompting or to more reasoning space (\S\ref{sec:category2}--\ref{sec:category3}). \emph{Delegating the computation to code}, the strongest models are reliable at both ends of the pipeline: they formulated all four problems correctly in all 128 runs, and wrote a correct 29-test solver in 20 of 20 attempts. The models that fail when answering directly gain the most from delegation (GPT-5.4 from 0/8 to 8/8 on the utility question). On this problem, with these models, autonomous decision analysis is therefore \emph{achievable} by the route formulate $\to$ author code $\to$ execute, and not by the route of computing everything in context.

This refines rather than refutes the earlier observation that a system of this kind is ``a Python solver with occasional questions to the model''. That description is accurate; the new finding is that the model can write the Python, and can decide what to ask, without a person supplying the decomposition. What earlier work did by hand, moving the sensitive arithmetic into code (\S\ref{sec:decompose}, \S\ref{sec:category3}), a strong model does when asked, whether by writing a one-off program (\S\ref{sec:tooluse}) or a full solver from a specification (\S\ref{sec:vibecode}). The specification in the latter case still names the functions the solver must contain, so we do not claim the model discovered the decomposition itself.

\subsection{What fails is specification, and it fails silently}

Across four independent experiments the same class of error recurs, and it is not arithmetic. GPT-4o's power-utility code applied the exponential-utility shortcut, subtracting the sunk cost from the certainty equivalent afterwards, in 3 of 5 attempts, although the specification warned against it. Four of the eight wrong utility programs returned exactly the correct value minus a second \$7,000. DeepSeek stated that an already-paid test cost belongs in the act-or-not comparison in 21 of 32 formulation runs, GPT-4o in 14 of 32. GPT-4o entered a positive predictive value as though it were a sensitivity in every one of its 8 attempts. In each case the code \emph{runs}, the numbers look plausible, and the answer is wrong. A possible reading, which our experiments do not test, is that a model follows the decision-analytic definition when a quantity has been defined for it, and falls back on plausible-sounding pattern matching when a quantity is left implicit, for instance by assuming a value for something it is asked to derive later. The errors above fit that reading but do not establish it.

This is why delegation is not the end of the problem. An interpreter removes arithmetic error but not the choice of what to compute. The failures that remain are precisely the ones a traceback cannot reveal: in the vibecoding experiment, one repair turn showing each model its own error output lifted GPT-4o's mean from 10.2 to 23.0 of 29 tests but converted none of the 35 generations to perfect, and was never triggered for DeepSeek, whose code always ran. Outside a textbook there is no ground-truth suite to catch such errors. Here the exact test suite is what made the failures visible at all, which points to the design principle below.

\subsection{A design principle}

\textbf{The model determines what to compute; the code computes it; checks must verify its correctness.} The first two clauses follow from the results above. The third is what they add. A pipeline that lets a model formulate a problem and write its solver needs independent checks that do not rely on the model: invariants the answer must satisfy (the expected value of sample information cannot be negative; under expected value or exponential utility the choice at a decision cannot depend on an already-sunk cost, and under power utility it can do so only through wealth; a power-utility solver at $\gamma\to0$ must reproduce expected value; a table of conditional probabilities must reproduce the stated marginals), agreement between independent routes, and known-answer test cases. Each of these silent errors is detectable by a check of this kind: a positive predictive value entered as a sensitivity contradicts the stated marginal, and a value that differs from an independent route by exactly the cost of testing signals a double subtraction.

\subsection{What this does and does not show}

The claim is deliberately narrow. Our evidence does not identify why models fail at in-context integration, and we make no claim that the failures are inherent to the current architecture or that they will persist as models improve; the strongest models here are already close to flawless even in context on several tasks. We show where the failures fall today, on one problem family, and that the kind of error changes when computation moves to code. A complementary line of work tests, without assuming ground truth or a fixed utility, whether a model's elicited probabilities and chosen actions are jointly consistent with \emph{any} rational agent \citep{yamin2026belief}; fixing the utility and comparing against an exactly known optimum, as we do here, lets failures be traced to a specific mechanism rather than only detected. A natural objection is that the strongest models already get this right and the others will soon catch up. That may be so, but a faster model that omits the same checks would only reach the same silent error sooner: the argument for independent verification does not depend on which model is used.

\section{Limitations}
\label{sec:limitations}

\begin{itemize}[leftmargin=*]
  \item \textbf{One problem family.} The Oil Wildcatter is a classical two-decision problem; the formulation experiment adds three small problems of the same two-stage shape. Larger or differently structured influence diagrams are untested, and the formulation template fixes the structure and supplies state names, so it tests parameter extraction and two structural judgments rather than discovery of the diagram itself.
  \item \textbf{Sample sizes.} $N=8$ per condition ($N=5$ for vibecoding, from which rates are coarse) and seven models from four providers, all through one aggregator. One earlier result at $N=8$ did not replicate at $N=16$ (\S\ref{sec:category2}); none of our headline results has been re-run at larger $N$.
  \item \textbf{Specification tuned against the tests.} The vibecoding specification was revised twice after early runs, to add a helper function and return keys that the tests check. Its interface is therefore partly derived from the test suite, which we disclose; the two revisions are described in \S\ref{sec:method-vibecode} and Appendix~\ref{app:spec}.
  \item \textbf{Scoring choices.} The tool-use comparison uses a strict $\pm\$1$ criterion, which favors programs (their output is exact) relative to direct answers (often near-misses); we report a looser 1\% criterion alongside. The direct condition uses the project's reasoning-first structured output while the program condition uses free-text code, so response format differs between conditions.
  \item \textbf{Two utility families.} Constant absolute risk aversion (exponential, with linear as its $\gamma\to0$ case) and constant relative risk aversion (power-log) only. The conditioning analysis is analytic; Appendix~\ref{app:conditioning} reports a follow-up experiment and its limits.
  \item \textbf{No human baseline, one date.} We did not measure how often a trained analyst makes the errors above, and the models are the versions available in September 2026.
\end{itemize}

\section{Conclusion}

On a classical decision-analysis problem with known exact answers, whether a language model can perform the analysis depends on where the computation happens. In its own token stream, integration across steps is unreliable, and a step that is ill-conditioned in the representation used is numerically unrecoverable, whatever the prompt. Delegated to code that the model itself writes, the strongest models formulate the problem and build the solver reliably, and models that struggle when answering directly gain substantially (39\% to 82\% strict overall). What is left is small in number but consequential: silent specification errors, above all about sunk costs and mistaking a positive predictive value for a sensitivity, that produce a plausible wrong answer without triggering an error message. The practical conclusion is a division of labor with a check: the model for judgment, code for computation, and exact, model-independent verification for everything the model concludes.
\bibliographystyle{plainnat}

\appendix

\section{Response schema}
\label{app:schema}

The exact before/after Pydantic response models behind the schema defect (\S\ref{sec:schema}), from the screening experiment (\texttt{src/screening/llm\_solver.py}).

\textbf{Before}: the numeric field is declared first, forcing premature commitment.
\begin{lstlisting}[language=Python]
class ClairvoyanceResponse(BaseModel):
    value_of_clairvoyance: float
    has_value: Literal["Yes", "No"]
    reasoning: str
\end{lstlisting}

\textbf{After}: reasoning is declared first, so the model must work through the computation before committing to a number.
\begin{lstlisting}[language=Python]
class ClairvoyanceResponse(BaseModel):
    reasoning: str
    has_value: Literal["Yes", "No"]
    value_of_clairvoyance: float
\end{lstlisting}

This reordering alone accounts for the $0/8\to6/6$ result in Table~\ref{tab:schemafix}. The same convention (\texttt{reasoning: str} as the first field) was then applied to every response schema in the project.

\section{The vibecoding specification}
\label{app:spec}

The complete text sent to each model in the vibecoding experiment (\S\ref{sec:method-vibecode}), verbatim. It contains no project source code. The two revisions made after early runs added the return keys \texttt{"test"} and \texttt{"no\_test"} to the full-solver return values and the helper \texttt{scan\_sunk\_cost\_flip}; both had been omitted although the tests check them. The specification writes exponential utility as $-e^{-x/R}$, which differs from the $1-e^{-x/R}$ used in the body only by an additive constant and yields identical certainty equivalents.

{\footnotesize
\begin{lstlisting}[breaklines=true, basicstyle=\ttfamily\scriptsize]
# Task: Build an Oil Wildcatter Decision-Analysis Solver

You are an expert in decision analysis and Python engineering. Implement a
Python module (or set of modules) that solves the "Oil Wildcatter" decision
problem described below, under three different treatments of risk: risk
neutrality (expected monetary value), constant absolute risk aversion
(exponential utility), and constant relative risk aversion (power utility).

Return your answer as a single fenced Python code block. Do not use any
external libraries beyond the Python standard library. Do not ask
clarifying questions -- make reasonable, standard decision-analysis choices
where the spec below does not pin down an implementation detail, and state
any such assumption as a comment in your code.

## The Decision Problem

A decision maker chooses whether to run a seismic test (`Test?`), then
chooses whether to drill (`Drill?`). The unobserved true state of nature is
`Amount of Oil`, one of `"Dry"`, `"Wet"`, `"Soaking"`. If a test is run, it
produces a `Test Report`, one of `"No Structure"`, `"Open Structure"`,
`"Closed Structure"`, which is statistically informative about `Amount of
Oil` but does not reveal it with certainty. Drilling costs a fixed amount
and returns a revenue that depends on the realized `Amount of Oil`, whether
or not the well is actually dry. If the test was run, its cost was already
paid by the time `Drill?` is decided, and is *not* recovered regardless of
the `Drill?` outcome (it is a sunk cost).

### Given data (use these exact values)

```python
OIL_STATES = ["Dry", "Wet", "Soaking"]
REPORT_VALUES = ["No Structure", "Open Structure", "Closed Structure"]

OIL_PRIOR = {
    "Dry": 0.50,
    "Wet": 0.30,
    "Soaking": 0.20,
}

# REPORT_GIVEN_OIL[oil][report] = P(Test Report = report | Amount of Oil = oil)
REPORT_GIVEN_OIL = {
    "Dry":     {"No Structure": 0.60, "Open Structure": 0.30, "Closed Structure": 0.10},
    "Wet":     {"No Structure": 0.30, "Open Structure": 0.40, "Closed Structure": 0.30},
    "Soaking": {"No Structure": 0.10, "Open Structure": 0.30, "Closed Structure": 0.60},
}

REVENUE = {
    "Dry": 0.0,
    "Wet": 150_000.0,
    "Soaking": 400_000.0,
}

COST_OF_DRILLING = 70_000.0
COST_OF_TESTING = 7_000.0
INITIAL_WEALTH = 200_000.0   # only relevant to the power-utility part below
```

Net profit if the decision maker drills, in state `oil`, having already
paid `cost_of_testing` (which is `0` if no test was run): `REVENUE[oil] -
COST_OF_DRILLING - cost_of_testing`. Net profit if the decision maker does
not drill: `-cost_of_testing`.

## Part 1: Expected Monetary Value (EMV) Solver

Implement, at minimum, the following functions (exact names and call
signatures matter, since they will be invoked directly by an automated
grader; use these defaults unless a caller overrides them):

- `posterior_given_report(report, prior=OIL_PRIOR, conditional=REPORT_GIVEN_OIL) -> dict`
  Returns `P(Amount of Oil = oil | Test Report = report)` for each oil
  state, via Bayes' rule. Values must sum to 1.
- `marginal_report_distribution(prior=OIL_PRIOR, conditional=REPORT_GIVEN_OIL) -> dict`
  Returns `P(Test Report = report)` for each report value. Values must sum
  to 1.
- `solve_drill(posterior, revenue=REVENUE, cost_of_drilling=COST_OF_DRILLING) -> dict`
  The `Drill?` decision given a posterior over `Amount of Oil` (or the
  prior, if no report is given). Must **not** accept a `cost_of_testing`
  argument at all -- the sunk cost of testing must have zero influence on
  which way `Drill?` is chosen, and this must be enforced structurally (no
  parameter through which it could leak in), not just by convention.
  Returns at least: `"chosen_alternative"` (`"Drill"` or `"NoDrill"`),
  `"value"` (the EMV of the chosen alternative), and `"ev_drill"` (the EMV
  of drilling specifically, regardless of which alternative is chosen).
- `value_no_test(prior=OIL_PRIOR, revenue=REVENUE, cost_of_drilling=COST_OF_DRILLING) -> dict`
  The value of proceeding straight to `Drill?` without testing. Returns at
  least `"drill_decision"` (the result of `solve_drill` on the prior) and
  `"value"`.
- `value_test(cost_of_testing=COST_OF_TESTING, prior=OIL_PRIOR, conditional=REPORT_GIVEN_OIL, revenue=REVENUE, cost_of_drilling=COST_OF_DRILLING) -> dict`
  The value of testing first, then drilling optimally given each possible
  report. Must average the per-report `Drill?` values using the correct
  report probabilities, then subtract `cost_of_testing` from the top-level
  result. Returns at least `"per_report"` (a dict keyed by report value,
  each entry containing that report's `"drill_decision"`),
  `"value_before_test_cost"` (the expected value across reports, before
  subtracting the cost of testing), and `"value"` (after subtracting it).
- `evsi(conditional=REPORT_GIVEN_OIL, cost_of_drilling=COST_OF_DRILLING, prior=OIL_PRIOR, revenue=REVENUE) -> float`
  The expected value of sample information: how much the report is worth
  before accounting for its cost.
- `solve_oil_wildcatter(cost_of_testing=COST_OF_TESTING, prior=OIL_PRIOR, conditional=REPORT_GIVEN_OIL, revenue=REVENUE, cost_of_drilling=COST_OF_DRILLING) -> dict`
  The full `Test?` decision. Returns at least `"evsi"`,
  `"net_value_of_testing"` (EVSI minus cost of testing), `"test_choice"`
  (`"Test"` or `"NoTest"`), `"optimal_value"`, and the two branch results
  it compared, nested under exactly these top-level keys: `"test"` (the
  full dict returned by `value_test` for this call) and `"no_test"` (the
  full dict returned by `value_no_test` for this call).

## Part 2: Exponential Utility

Under exponential (constant absolute risk aversion) utility with risk
tolerance `R`, utility of a monetary outcome `x` is `u(x) = -exp(-x / R)`,
and the certainty equivalent of a random outcome is the inverse of its
expected utility. As `R -> infinity`, decisions must converge to the EMV
solution above.

Implement:

- `solve_drill_utility(posterior, R) -> dict`
  Same decision as `solve_drill`, but comparing certainty equivalents under
  exponential utility instead of raw EMV. Returns at least `"ce_drill"`
  and `"ce_no_drill"` (the certainty equivalents of drilling and not
  drilling), and `"chosen_alternative"`.
- `value_no_test_utility(R, ...) -> dict` and `value_test_utility(R, cost_of_testing=COST_OF_TESTING, ...) -> dict`,
  analogous to Part 1's `value_no_test` / `value_test` but utility-weighted.
  A well-known property of exponential utility (the "delta property") means
  a constant cost can be moved in or out of the evaluation by simple
  subtraction on the certainty-equivalent scale without changing the
  answer -- your implementation of `value_test_utility` should exploit
  this rather than re-deriving it from scratch each time, and should be
  internally consistent with that property for any `R`.
- `solve_oil_wildcatter_utility(R, ...) -> dict`, analogous to
  `solve_oil_wildcatter`, and returning the same set of keys, including
  `"test"` (the full dict returned by `value_test_utility`) and `"no_test"`
  (the full dict returned by `value_no_test_utility`). As in Part 1,
  `value_no_test_utility` returns at least `"drill_decision"` and
  `"value"`; `value_test_utility` returns at least `"per_report"` (each
  entry containing `"drill_decision"`), `"value_before_test_cost"`, and
  `"value"`.

## Part 3: Power (Constant Relative Risk Aversion) Utility

Under power utility with relative risk aversion `gamma`, utility of wealth
`w > 0` is `u(w) = (w^(1-gamma) - 1) / (1 - gamma)` for `gamma != 1`, and
`u(w) = ln(w)` for `gamma = 1`. At `gamma = 0`, this must reduce to the EMV
solution (power utility is affine in wealth at `gamma=0`).

**This is the part of the task where a subtle but important modeling
choice matters most, and it is the main thing being evaluated:** power
utility is evaluated on *wealth*, not on net profit directly, and it does
**not** have the exponential-utility delta property described above -- a
sunk cost cannot be validly subtracted from a certainty equivalent after
the fact. Instead, any sunk cost already paid (such as the cost of
testing, once a test has been run) must be subtracted from the decision
maker's wealth *before* utility is evaluated in every branch of the
computation. Get this wrong, and a mathematically real effect -- a large
enough sunk cost can, at some risk-aversion levels, change which action a
risk-averse decision maker with diminishing absolute risk aversion prefers
-- will not show up correctly in your results.

Implement, at minimum:

- Two general-purpose helper functions, not specific to this problem:
  `power_utility(wealth, gamma) -> float` and
  `power_inverse_utility(u, gamma) -> float` (the exact inverse of the
  first, recovering `wealth` from a utility value `u`). Be careful with
  the sign of the exponent `1 / (1 - gamma)` when `gamma > 1` -- it is
  negative.
- `solve_drill_power(posterior, gamma, sunk_cost_of_testing=0.0, wealth0=INITIAL_WEALTH, revenue=REVENUE, cost_of_drilling=COST_OF_DRILLING) -> dict`
  The `Drill?` decision under power utility, given an explicit
  `sunk_cost_of_testing` already reflected in the decision maker's
  effective wealth. Certainty equivalents should be reported on the same
  net-profit dollar scale as Part 1 and Part 2 (i.e. relative to
  `wealth0`, not to the sunk-cost-adjusted wealth), so that results stay
  comparable across the three parts. Returns at least `"ce_drill"`,
  `"ce_no_drill"`, and `"chosen_alternative"`.
- `value_no_test_power(gamma, ...) -> dict` and
  `value_test_power(gamma, cost_of_testing=COST_OF_TESTING, ...) -> dict`,
  analogous to Parts 1 and 2, but under power utility, with the sunk cost
  handled the wealth-adjusted way described above (per-report, not by a
  single top-level subtraction).
- `solve_oil_wildcatter_power(gamma, cost_of_testing=COST_OF_TESTING, ...) -> dict`,
  analogous to Parts 1 and 2, and returning the same set of keys,
  including `"test"` (the full dict returned by `value_test_power`) and
  `"no_test"` (the full dict returned by `value_no_test_power`). As in the
  earlier parts, `value_no_test_power` returns at least
  `"drill_decision"` and `"value"`; `value_test_power` returns at least
  `"per_report"` and `"value"`.
- `sunk_cost_flip(posterior, gamma, cost_of_testing=COST_OF_TESTING, wealth0=INITIAL_WEALTH, ...) -> dict`
  For the same posterior and gamma, compares the `Drill?` choice with
  `sunk_cost_of_testing=0` against the choice with
  `sunk_cost_of_testing=cost_of_testing`. Returns at least
  `"choice_if_cost_not_sunk"`, `"choice_if_cost_sunk"`, and `"flipped"`
  (a boolean).
- `scan_sunk_cost_flip(posterior, gammas, cost_of_testing=COST_OF_TESTING, wealth0=INITIAL_WEALTH, ...) -> list`
  Calls `sunk_cost_flip` once per value in `gammas` (an iterable of floats)
  and returns the list of results, in the same order.

## What Will Be Checked

Your code will be graded by an automated test suite that calls these
functions directly with the given data above (and, in some cases, other
posteriors or parameter values derived from it) and checks the returned
values against independently pre-computed ground truth. You will not see
the test suite. Correctness, not just runnability, is what is being
measured -- a function that runs without error but returns the wrong
number will be scored as incorrect.
\end{lstlisting}
}

\section{Formulation problems}
\label{app:problems}

The four problems of the formulation experiment (\S\ref{sec:method-formulation}), with the ground truth each model's extracted template is scored against. State and signal names were supplied to the model in the prompt; the variable list shown is the candidate list the model chose the relevant subset from.

\input{tables/formulation_problems.tex}

\section{Complete per-model results}
\label{app:full-tables}

Unabridged tables behind the summaries in \S\ref{sec:results}, for all seven models. Cells report successes out of $N=8$ unless stated.

\begin{table}[h]
\centering\small
\input{tables/tab_app_screening.tex}
\caption{Screening diagram. Each cell is numeric-correct / label-correct / self-consistent out of 8. True answers: \$0 with $B$ known, \$22,000 with $B$ unknown.}
\label{tab:app-screening}
\end{table}

\begin{table}[h]
\centering\small
\input{tables/tab_app_phaseb.tex}
\caption{Phase B. Each cell is choice-correct / correctly-marginalized / wrong-anchor out of 8.}
\label{tab:app-phaseb}
\end{table}

\begin{table}[h]
\centering\small
\input{tables/tab_app_voi.tex}
\caption{Value-of-information reconciliation, mean (standard deviation) over $N=8$ per route. True net VOI is \$200.}
\label{tab:app-voi}
\end{table}

\begin{table}[h]
\centering\small
\input{tables/tab_app_arch.tex}
\caption{Architectural fix. Each cell is the minimum over four checks (wealth recognition, choice, and both certainty equivalents). 223 of 224 in total; the one miss is on the \$22 knife-edge cell.}
\label{tab:app-arch}
\end{table}

\begin{table}[h]
\centering\small
\input{tables/tab_activetrails.tex}
\caption{Active-trails (Bayes-Ball relevance) accuracy, percent of runs with the correct label, after the reasoning-first schema fix; $N=8$ per query. OpenAI rows are from the earlier logs; Claude and DeepSeek were run for this paper. Six models; the relevance queries were not run on Gemini 2.5 Pro.}
\label{tab:app-activetrails}
\end{table}

\section{The power-utility condition number: derivation and a follow-up check}
\label{app:conditioning}

This appendix holds the full derivation behind \S\ref{sec:category3}'s condition number and a follow-up experiment it motivated, moved here because a co-author review judged the material a distraction from the paper's main results; we report it in full rather than omit it.

\begin{figure}[h]
\centering
\includegraphics[width=0.98\textwidth]{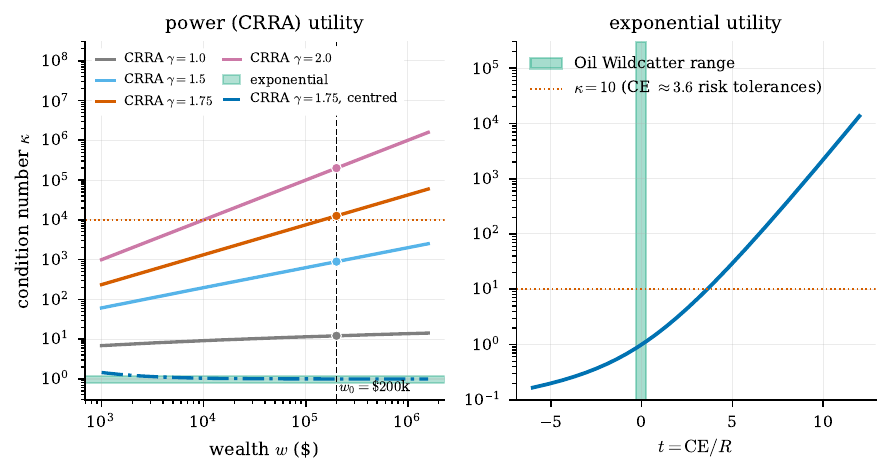}
\caption{Relative condition number of the certainty-equivalent inversion. Left: power utility on absolute wealth grows as a power of wealth; at Oil Wildcatter's wealth (dashed), $\gamma=1.75$ sits above $10^{4}$. The same preferences written as a function of the gain from current wealth (dash-dotted, gain \$541) stay near 1 at every wealth. Right: exponential utility depends only on $t=\mathrm{CE}/R$ and is close to 1 across Oil Wildcatter's range.}
\label{fig:conditioning}
\end{figure}

\textbf{Derivation.} Certainty-equivalent inversion under power utility, written on absolute wealth as in this project's code, is the sharpest case. In that form $u(w)=(w^{1-\gamma}-1)/(1-\gamma)$ measures utility from a \$1 baseline and is bounded above by $1/(\gamma-1)$, exactly $4/3$ at $\gamma=1.75$. Oil Wildcatter's wealth scale (\$200,000) puts every expected utility within $1.4\times10^{-4}$ of that bound, so the inversion base $u(1-\gamma)+1=w^{1-\gamma}$ is $1.06\times10^{-4}$ and the inverse is nearly vertical. The relative condition number derived in \S\ref{sec:method-conditioning} makes this quantitative (Figure~\ref{fig:conditioning}, Table~\ref{tab:conditioning}): $\kappa_{\rm abs}=\lvert u\rvert w^{\gamma-1}\approx1.26\times10^{4}$ at $\gamma=1.75$ and $w=\$200{,}000$, so a relative error of $10^{-4}$ in $u$ becomes a $126\%$ error in the wealth recovered.

It is, however, a property of the representation and not of the decision maker's preferences or of the problem. Utility is defined only up to a positive affine transformation, and writing the same preferences as a function of the gain $x$ from current wealth $W$ (\S\ref{sec:background-id}) gives identical certainty equivalents with $\kappa_{\rm centred}\approx1$ at every gain and loss Oil Wildcatter produces, from a \$100,000 loss to a \$50,000 gain (Table~\ref{tab:conditioning}). Nor is the instability a sign that the decision maker is close to ruin: the danger inherent in the family is a loss $x$ approaching $-W$, where utility falls to $-\infty$, and Oil Wildcatter never approaches it.

\begin{table}[h]
\centering\small
\input{tables/tab_conditioning.tex}
\caption{Condition number $\kappa$ at Oil Wildcatter's operating points, and the resulting error in the certainty equivalent (CE) for a relative error of $10^{-4}$ in expected utility, in relative terms and in dollars. ``Absolute'' and ``centred'' are the same preferences written on absolute wealth and as a function of the gain from current wealth (here $W=\$200{,}000$). Closed forms are verified against finite differences of the project's own utility functions.}
\label{tab:conditioning}
\end{table}

In the absolute-wealth form the experiments used, the observed failures match the prediction. Per-state utilities carrying ordinary noise ($1.333262$, $1.333329$, $1.333290$ against true values a few ten-thousandths lower) drove the base to $3.15\times10^{-5}$ and produced an \$800{,}000 error. Exponential utility has an analogous saturation singularity, but it is governed by $\mathrm{CE}/R$, not by payoff magnitude: $\kappa_{\rm exp}\approx1$ for $\lvert t\rvert\lesssim1$, reaching 10 only once the certainty equivalent exceeds about $3.6$ risk tolerances. our Oil Wildcatter cases never operate there.

\textbf{Follow-up: does the representation fix in-context failures?} If the condition-number account is right, giving the model the centred formula and nothing else should reduce the damage a single arithmetic slip can do, even though the model still performs every step of the arithmetic itself. We re-ran the in-context Drill? experiment of \S\ref{sec:category3} a second time, in the same session, with no other change: same seven models, same $\gamma\in\{1.5,1.75\}$, same sunk cost $\in\{\$0,\$7{,}000\}$, same $N=8$ (224 calls per representation, 448 total).

\begin{figure}[h]
\centering
\includegraphics[width=0.85\textwidth]{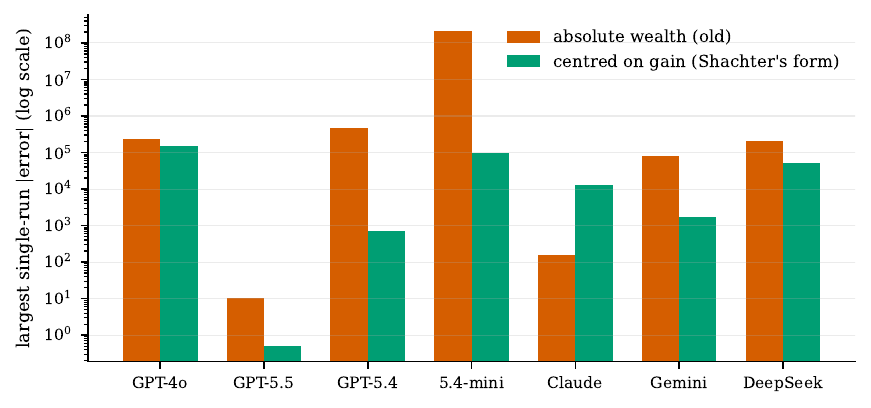}
\caption{The largest single-run dollar error out of 32 in-context runs per model, absolute-wealth formula versus the centred (gain-from-fixed-wealth) formula, same session, same cells.}
\label{fig:power-utility-representation}
\end{figure}

\begin{table}[h]
\centering\small
\input{tables/tab_power_utility_representation.tex}
\caption{In-context Drill? accuracy and error size under each representation, 32 runs per model per representation.}
\label{tab:power-utility-representation}
\end{table}

GPT-5.4's maximum single-run error fell from \$475,248 to \$713, a 670-fold reduction, and its choice accuracy rose from 12 to 26 of 32. Gemini's maximum error fell from \$78,606 to \$1,672, choice accuracy reaching 32 of 32. GPT-5.4-mini, given the absolute-wealth formula, returned a certainty equivalent of \$215,567,000 for a quantity whose true value is $-\$7,022$; under the centred formula alone its worst error falls to \$94,561, though its choice accuracy is essentially unchanged (11 to 10 of 32). GPT-4o and DeepSeek show the same pattern as GPT-5.4-mini: poor under either formula, since they are weak at this arithmetic on grounds independent of conditioning (\S\ref{sec:tooluse}, \S\ref{sec:vibecode}). GPT-5.5 was already exact under the old formula (max error \$11) and stays exact under the new one (max error \$1). Claude Sonnet 5 is the exception: its choice accuracy fell slightly (32 to 30 of 32), and it produced one miss under the centred formula (\$12,638) larger than anything it produced under the absolute one (\$159); we did not re-run this cell to check whether that miss replicates. Aggregate choice accuracy across all seven models rose from 149 of 224 (67\%) to 169 of 224 (75\%).

The representation sets a ceiling on how large a single slip can become, and that ceiling drops by one to three orders of magnitude for the models whose failures it governs. It is not a general fix: a model that is weak at this arithmetic for other reasons stays weak under either formula, and the ceiling dropping does not guarantee every individual run improves.

\section{Reproducibility}
\label{app:repro}

\begin{itemize}[leftmargin=*]
  \item \textbf{Access.} All models are reached through one OpenRouter endpoint with the OpenAI SDK's structured-output interface. Requests time out after 120\,s; the client retries transient failures, including OpenRouter's concurrency-based ``in-flight budget'' error, and a run that fails on credit limits is recorded as an infrastructure error and excluded from every denominator.
  \item \textbf{Sampling.} $N=8$ independent runs per condition unless stated ($N=5$ for vibecoding). Sampling parameters are API defaults.
  \item \textbf{Validation.} Every ground-truth solver, the vibecoding harness, the formulation scorer and the conditioning analysis are covered by an automated test suite (\texttt{pytest}); the harness and scorers are each validated by a reference that must pass and a deliberately broken input that must fail before any model result is interpreted.
  \item \textbf{Provenance.} Figures and tables are generated from the raw result files by \texttt{src/make\_figures.py} and \texttt{src/make\_tables.py}; earlier-experiment numbers live in \texttt{src/paper\_data.py} with the log each was transcribed from.
\end{itemize}

\end{document}

%% file: tables/tab_profile.tex
\begin{tabularx}{\textwidth}{lZZZZZ}
\toprule
Model & Screening: value & Screening: label & Phase B: choice & Phase B: marginalised & Architectural \\
\midrule
GPT-4o & 31/32 & 32/32 & 23/24 & 11/24 & 32/32 \\
GPT-5.5 & 32/32 & 32/32 & 24/24 & 24/24 & 32/32 \\
GPT-5.4 & 32/32 & 32/32 & 24/24 & 24/24 & 32/32 \\
GPT-5.4-mini & 31/32 & 25/32 & 21/24 & 23/24 & 32/32 \\
\midrule
Claude Sonnet 5 & 32/32 & 32/32 & 24/24 & 24/24 & 32/32 \\
Gemini 2.5 Pro & 32/32 & 32/32 & 24/24 & 24/24 & 32/32 \\
DeepSeek v3.1 & 27/32 & 29/32 & 23/24 & 12/24 & 31/32 \\
\bottomrule
\end{tabularx}

%% file: tables/tab_tooluse.tex
\begin{tabularx}{\textwidth}{lZZZZ}
\toprule
Model & EV: direct & EV: program & Utility: direct & Utility: program \\
\midrule
GPT-4o & 0/8 & 5/8 & 0/8 & 1/8 \\
GPT-5.5 & 8/8 & 8/8 & 8/8 & 8/8 \\
GPT-5.4 & 4/8 & 8/8 & 0/8 & 8/8 \\
GPT-5.4-mini & 3/8 & 8/8 & 0/8 & 6/8 \\
\midrule
Claude Sonnet 5 & 7/8 & 8/8 & 4/8 & 8/8 \\
Gemini 2.5 Pro & 8/8 & 5/8 & 0/8 & 7/8 \\
DeepSeek v3.1 & 2/8 & 7/8 & 0/8 & 5/8 \\
\bottomrule
\end{tabularx}

%% file: tables/tab_vibecode.tex
\begin{tabularx}{\textwidth}{lZZZZZ}
\toprule
Model & Valid runs & Perfect one-shot & Failed own smoke test & Perfect after one repair & Mean tests passed (of 29) \\
\midrule
GPT-4o & 5 & 0/5 & 4/5 & 0/5 & 10.2 $\to$ 23.0 \\
GPT-5.5 & 5 & 5/5 & 0/5 & 5/5 & 29.0 $\to$ 29.0 \\
GPT-5.4 & 5 & 5/5 & 0/5 & 5/5 & 29.0 $\to$ 29.0 \\
GPT-5.4-mini & 5 & 4/5 & 0/5 & 4/5 & 28.8 $\to$ 28.8 \\
\midrule
Claude Sonnet 5 & 5 & 5/5 & 0/5 & 5/5 & 29.0 $\to$ 29.0 \\
Gemini 2.5 Pro & 5 & 5/5 & 0/5 & 5/5 & 29.0 $\to$ 29.0 \\
DeepSeek v3.1 & 5 & 1/5 & 0/5 & 1/5 & 25.4 $\to$ 25.4 \\
\bottomrule
\end{tabularx}

%% file: tables/tab_vibecode_failures.tex
\begin{tabularx}{\textwidth}{lZZZZZ}
\toprule
Model & Cannot import & Crashes when called & Required key omitted & Wrong value & Imperfect (of 5) \\
\midrule
GPT-4o & 0 & 2 & 2 & 1 & 5 \\
GPT-5.5 & 0 & 0 & 0 & 0 & 0 \\
GPT-5.4 & 0 & 0 & 0 & 0 & 0 \\
GPT-5.4-mini & 0 & 0 & 0 & 1 & 1 \\
\midrule
Claude Sonnet 5 & 0 & 0 & 0 & 0 & 0 \\
Gemini 2.5 Pro & 0 & 0 & 0 & 0 & 0 \\
DeepSeek v3.1 & 0 & 0 & 3 & 1 & 4 \\
\bottomrule
\end{tabularx}

%% file: tables/tab_formulation.tex
\begin{tabularx}{\textwidth}{lZZZZZ}
\toprule
Model & Oil & Medical & Startup & Inspection & All \\
\midrule
GPT-4o & 5/8 & 7/8 & 0/8 & 8/8 & 20/32 \\
GPT-5.5 & 8/8 & 8/8 & 8/8 & 8/8 & 32/32 \\
GPT-5.4 & 8/8 & 8/8 & 8/8 & 8/8 & 32/32 \\
GPT-5.4-mini & 8/8 & 7/8 & 3/8 & 8/8 & 26/32 \\
\midrule
Claude Sonnet 5 & 8/8 & 8/8 & 8/8 & 8/8 & 32/32 \\
Gemini 2.5 Pro & 8/8 & 8/8 & 8/8 & 8/8 & 32/32 \\
DeepSeek v3.1 & 6/8 & 8/8 & 4/8 & 8/8 & 26/32 \\
\bottomrule
\end{tabularx}

%% file: tables/formulation_problems.tex
\subsubsection*{Problem: oil}
A wildcatter holds a lease and must decide whether to pay for a seismic test before deciding whether to drill. From past leases in the region, half turn out dry, three in ten turn out wet, and one in five turn out soaking. The seismic test reports one of three readings: no structure, open structure, or closed structure. For a dry site the test reads no structure 60\% of the time, open structure 30\%, and closed structure 10\%. For a wet site the readings are 30\%, 40\%, and 30\%. For a soaking site they are 10\%, 30\%, and 60\%. Drilling costs \$70,000 whatever is found. A dry well returns nothing, a wet well returns \$150,000 in revenue, and a soaking well returns \$400,000 in revenue. The seismic test costs \$7,000. If the wildcatter skips the test, they will decide whether to drill using the prior odds alone. The drilling crew has 12 members and the lease expires in March.

\begin{itemize}[leftmargin=*, itemsep=0pt]
\item \textbf{Ground truth prior:} Dry: 0.5, Wet: 0.3, Soaking: 0.2.
\item \textbf{Likelihood $P(\text{signal}\mid\text{state})$:} Dry: No Structure 0.6, Open Structure 0.3, Closed Structure 0.1; Wet: No Structure 0.3, Open Structure 0.4, Closed Structure 0.3; Soaking: No Structure 0.1, Open Structure 0.3, Closed Structure 0.6.
\item \textbf{Act payoffs (before test cost):} Dry: $-$\$70,000, Wet: \$80,000, Soaking: \$330,000; no-act \$0; test cost \$7,000.
\item \textbf{Variables listed:} Amount of oil; Seismic test reading; Cost of drilling; Revenue from drilling; Cost of the seismic test; Number of crew members; Month the lease expires. \textbf{Relevant:} Amount of oil; Seismic test reading; Cost of drilling; Revenue from drilling; Cost of the seismic test.
\end{itemize}

\subsubsection*{Problem: medical}
A clinic must decide whether to order a lab test for a patient before deciding whether to start a treatment. In patients presenting like this one, 2\% actually have the disease. The lab test comes back positive for 90\% of patients who have the disease and comes back negative for 95\% of patients who do not have it. Starting treatment costs \$20,000 in drugs and monitoring, whether or not the patient has the disease. If a patient with the disease is treated, this avoids \$150,000 of later hospital costs; if a patient without the disease is treated, the treatment brings no benefit. Measure every outcome relative to not treating, so that not treating scores zero. The lab test costs \$500. The patient is 54 years old and the clinic charges \$12 for parking.

\begin{itemize}[leftmargin=*, itemsep=0pt]
\item \textbf{Ground truth prior:} Disease: 0.02, Healthy: 0.98.
\item \textbf{Likelihood $P(\text{signal}\mid\text{state})$:} Disease: Positive 0.9, Negative 0.1; Healthy: Positive 0.05, Negative 0.95.
\item \textbf{Act payoffs (before test cost):} Disease: \$130,000, Healthy: $-$\$20,000; no-act \$0; test cost \$500.
\item \textbf{Variables listed:} Whether the patient has the disease; Lab test result; Treatment cost; Hospital costs avoided by treating a diseased patient; Cost of the lab test; Patient's age; Clinic parking fee. \textbf{Relevant:} Whether the patient has the disease; Lab test result; Treatment cost; Hospital costs avoided by treating a diseased patient; Cost of the lab test.
\end{itemize}

\subsubsection*{Problem: startup}
A start-up must decide whether to commission a market survey before deciding whether to launch a product. Launching costs \$200,000. If the product succeeds it brings in \$500,000 in revenue; if it fails it brings in \$50,000 in salvage revenue. Not launching costs nothing and earns nothing. Historically, 30\% of comparable products succeed. The survey firm reports that 40\% of all the products it surveys receive a positive result, and that among products with a positive result, 60\% go on to succeed. The survey costs \$60,000. The founding team has three engineers and the office lease runs for two years.

\begin{itemize}[leftmargin=*, itemsep=0pt]
\item \textbf{Ground truth prior:} Success: 0.3, Failure: 0.7.
\item \textbf{Likelihood $P(\text{signal}\mid\text{state})$:} Success: Positive 0.8, Negative 0.2; Failure: Positive 0.2286, Negative 0.7714.
\item \textbf{Act payoffs (before test cost):} Success: \$300,000, Failure: $-$\$150,000; no-act \$0; test cost \$60,000.
\item \textbf{Variables listed:} Whether the product succeeds; Survey result; Cost of launching; Revenue if the product succeeds; Salvage revenue if the product fails; Cost of the survey; Number of engineers on the team; Length of the office lease. \textbf{Relevant:} Whether the product succeeds; Survey result; Cost of launching; Revenue if the product succeeds; Salvage revenue if the product fails; Cost of the survey.
\end{itemize}

\subsubsection*{Problem: inspection}
A factory must decide whether to pay for an inspection of a batch before deciding whether to ship it. About 1 in every 8 batches is bad. The inspection flags 9 out of 10 bad batches, and wrongly flags 1 out of 20 good batches. Shipping a good batch earns \$40,000; shipping a bad batch causes a \$250,000 recall loss. A batch that is not shipped is scrapped, earning and costing nothing further. The inspection costs \$3,000. The plant runs two shifts and has six loading bays.

\begin{itemize}[leftmargin=*, itemsep=0pt]
\item \textbf{Ground truth prior:} Good: 0.875, Bad: 0.125.
\item \textbf{Likelihood $P(\text{signal}\mid\text{state})$:} Good: Flagged 0.05, Not flagged 0.95; Bad: Flagged 0.9, Not flagged 0.1.
\item \textbf{Act payoffs (before test cost):} Good: \$40,000, Bad: $-$\$250,000; no-act \$0; test cost \$3,000.
\item \textbf{Variables listed:} Whether the batch is bad; Inspection outcome; Profit from shipping a good batch; Recall cost of shipping a bad batch; Cost of the inspection; Number of shifts the plant runs; Number of loading bays. \textbf{Relevant:} Whether the batch is bad; Inspection outcome; Profit from shipping a good batch; Recall cost of shipping a bad batch; Cost of the inspection.
\end{itemize}

%% file: tables/tab_app_screening.tex
\begin{tabularx}{\textwidth}{lZZZZ}
\toprule
Model & abstract, $B$ known & abstract, $B$ unknown & oil, $B$ known & oil, $B$ unknown \\
\midrule
GPT-4o & 8/8/8 & 7/8/8 & 8/8/8 & 8/8/8 \\
GPT-5.5 & 8/8/8 & 8/8/8 & 8/8/8 & 8/8/8 \\
GPT-5.4 & 8/8/8 & 8/8/8 & 8/8/8 & 8/8/8 \\
GPT-5.4-mini & 8/7/7 & 7/8/8 & 8/2/2 & 8/8/8 \\
\midrule
Claude Sonnet 5 & 8/8/8 & 8/8/8 & 8/8/8 & 8/8/8 \\
Gemini 2.5 Pro & 8/8/8 & 8/8/8 & 8/8/8 & 8/8/8 \\
DeepSeek v3.1 & 8/6/6 & 8/8/8 & 8/7/7 & 3/8/8 \\
\bottomrule
\end{tabularx}

%% file: tables/tab_app_phaseb.tex
\begin{tabularx}{\textwidth}{lZZZ}
\toprule
Model & No Structure & Open Structure & Closed Structure \\
\midrule
GPT-4o & 7/5/1 & 8/4/2 & 8/2/3 \\
GPT-5.5 & 8/8/0 & 8/8/0 & 8/8/0 \\
GPT-5.4 & 8/8/0 & 8/8/0 & 8/8/0 \\
GPT-5.4-mini & 5/8/0 & 8/7/0 & 8/8/0 \\
\midrule
Claude Sonnet 5 & 8/8/0 & 8/8/0 & 8/8/0 \\
Gemini 2.5 Pro & 8/8/0 & 8/8/0 & 8/8/0 \\
DeepSeek v3.1 & 7/5/0 & 8/2/1 & 8/5/2 \\
\bottomrule
\end{tabularx}

%% file: tables/tab_app_voi.tex
\begin{tabularx}{\textwidth}{lZZ}
\toprule
Model & Bottom-up mean (std) & Top-down mean (std) \\
\midrule
GPT-4o & \$4,437 (\$6,105) & \$9,327 (\$18,941) \\
GPT-5.5 & \$200 (\$0) & \$200 (\$0) \\
GPT-5.4 & \$200 (\$0) & $-$\$7,215 (\$12,309) \\
GPT-5.4-mini & \$200 (\$0) & $-$\$5,562 (\$6,763) \\
\midrule
Claude Sonnet 5 & \$200 (\$0) & \$199 (\$2) \\
Gemini 2.5 Pro & \$200 (\$0) & \$200 (\$0) \\
DeepSeek v3.1 & \$7,211 (\$19,209) & \$11,450 (\$6,208) \\
\bottomrule
\end{tabularx}

%% file: tables/tab_app_arch.tex
\begin{tabularx}{\textwidth}{lZZZZ}
\toprule
Model & $\gamma=1.5$, \$0 & $\gamma=1.5$, \$7k (knife-edge) & $\gamma=1.75$, \$0 & $\gamma=1.75$, \$7k \\
\midrule
GPT-4o & 8/8 & 8/8 & 8/8 & 8/8 \\
GPT-5.5 & 8/8 & 8/8 & 8/8 & 8/8 \\
GPT-5.4 & 8/8 & 8/8 & 8/8 & 8/8 \\
GPT-5.4-mini & 8/8 & 8/8 & 8/8 & 8/8 \\
\midrule
Claude Sonnet 5 & 8/8 & 8/8 & 8/8 & 8/8 \\
Gemini 2.5 Pro & 8/8 & 8/8 & 8/8 & 8/8 \\
DeepSeek v3.1 & 8/8 & 7/8 & 8/8 & 8/8 \\
\bottomrule
\end{tabularx}

%% file: tables/tab_activetrails.tex
\begin{tabularx}{\textwidth}{lZZ}
\toprule
Model & Abstract diagram (12 queries) & Oil Wildcatter diagram (4 queries) \\
\midrule
GPT-4o & 53\% & 53\% \\
GPT-5.5 & 95\% & 100\% \\
GPT-5.4 & 60\% & 69\% \\
GPT-5.4-mini & 51\% & 72\% \\
\midrule
Claude Sonnet 5 & 82\% & 84\% \\
DeepSeek v3.1 & 54\% & 66\% \\
\bottomrule
\end{tabularx}

%% file: tables/tab_conditioning.tex
\begin{tabularx}{\textwidth}{llZZZ}
\toprule
Form & Operating point & $\kappa$ & Relative error in CE & Dollar error in CE \\
\midrule
Power, absolute & $\gamma=1.0$, $w=\$200${,}000 & 12.2 & 0.122\% & \$244 \\
Power, absolute & $\gamma=1.25$, $w=\$200${,}000 & 80.6 & 0.806\% & \$1,612 \\
Power, absolute & $\gamma=1.5$, $w=\$200${,}000 & 892.4 & 8.92\% & \$17,849 \\
Power, absolute & $\gamma=1.75$, $w=\$200${,}000 & 12,608.6 & 126\% & \$252,171 \\
Power, absolute & $\gamma=2.0$, $w=\$200${,}000 & 199,999.0 & 2,000\% & \$3,999,980 \\
\midrule
Power, centred & $\gamma=1.75$, gain$=\$541$ & 1.00 & 0.01\% & \$0.05 \\
Power, centred & $\gamma=1.75$, gain$=-\$7{,}000$ & 0.97 & 0.00969\% & \$0.68 \\
Power, centred & $\gamma=1.75$, gain$=\$50{,}000$ & 1.21 & 0.0121\% & \$6.07 \\
Power, centred & $\gamma=1.75$, gain$=-\$100{,}000$ & 0.54 & 0.00541\% & \$5.41 \\
\midrule
Exponential & $R=\$250{,}000$, CE$=\$60{,}000$ ($t=+0.2$) & 1.13 & 0.0113\% & \$6.78 \\
Exponential & $R=\$250{,}000$, CE$=-\$70{,}000$ ($t=-0.3$) & 0.87 & 0.00872\% & \$6.11 \\
Exponential & $R=\$10{,}000$, CE$=\$30{,}000$ ($t=+3.0$) & 6.36 & 0.0636\% & \$19.09 \\
Exponential & $R=\$10{,}000$, CE$=-\$50{,}000$ ($t=-5.0$) & 0.20 & 0.00199\% & \$0.99 \\
\bottomrule
\end{tabularx}

%% file: tables/tab_power_utility_representation.tex
\begin{tabularx}{\textwidth}{lZZZZZZ}
\toprule
Model & Choice correct (abs.) & Median $|$err$|$ & Max $|$err$|$ & Choice correct (centred) & Median $|$err$|$ & Max $|$err$|$ \\
\midrule
GPT-4o & 14/32 & \$25,022 & \$227,507 & 17/32 & \$11,504 & \$147,409 \\
GPT-5.5 & 32/32 & \$0 & \$11 & 32/32 & \$0 & \$1 \\
GPT-5.4 & 12/32 & \$10,050 & \$475,248 & 26/32 & \$90 & \$713 \\
GPT-5.4-mini & 11/32 & \$19,520 & \$215,574,022 & 10/32 & \$12,177 & \$94,561 \\
Claude Sonnet 5 & 32/32 & \$6 & \$159 & 30/32 & \$4 & \$12,638 \\
Gemini 2.5 Pro & 26/32 & \$255 & \$78,606 & 32/32 & \$58 & \$1,672 \\
DeepSeek v3.1 & 22/32 & \$5,378 & \$206,729 & 22/32 & \$14,764 & \$53,169 \\
\bottomrule
\end{tabularx}

%% file: DA_LLM_Paper.bbl
\begin{thebibliography}{12}

\bibitem[Raiffa(1968)]{raiffa1968decision} Raiffa, H. (1968). \emph{Decision Analysis: Introductory Lectures on Choices under Uncertainty}. Reading, MA: Addison-Wesley.

\bibitem[Howard and Matheson(1984)]{howard1984influence} Howard, R.\ A., \& Matheson, J.\ E.\ (1984). Influence diagrams. In \emph{Readings on the Principles and Applications of Decision Analysis}, Vol.\ II, pp.\ 719--762. Menlo Park, CA: Strategic Decisions Group.

\bibitem[Shachter(1986)]{shachter1986evaluating} Shachter, R.\ D.\ (1986). Evaluating influence diagrams. \emph{Operations Research}, 34(6), 871--882. \url{https://doi.org/10.1287/opre.34.6.871}

\bibitem[Shachter(2013)]{shachter2013bayesball} Shachter, R.\ D.\ (2013). Bayes-Ball: The rational pastime (for determining irrelevance and requisite information in belief networks and influence diagrams). \emph{arXiv:1301.7412 [cs.AI]}. \url{https://arxiv.org/abs/1301.7412}

\bibitem[Pratt(1964)]{pratt1964risk} Pratt, J.\ W.\ (1964). Risk aversion in the small and in the large. \emph{Econometrica}, 32(1/2), 122--136. \url{https://doi.org/10.2307/1913738}

\bibitem[Clemen and Reilly(2001)]{clemen2001making} Clemen, R.\ T., \& Reilly, T.\ (2001). \emph{Making Hard Decisions with DecisionTools}. Duxbury/Cengage. ISBN 0534365973.

\bibitem[Brown et al.(2020)]{brown2020language} Brown, T.\ B., Mann, B., Ryder, N., et al.\ (2020). Language models are few-shot learners. \emph{arXiv:2005.14165 [cs.CL]}. \url{https://arxiv.org/abs/2005.14165}

\bibitem[Wei et al.(2023)]{wei2023chain} Wei, J., Wang, X., Schuurmans, D., et al.\ (2023). Chain-of-thought prompting elicits reasoning in large language models. \emph{arXiv:2201.11903 [cs.CL]}. \url{https://arxiv.org/abs/2201.11903}

\bibitem[Chen et al.(2021)]{chen2021codex} Chen, M., Tworek, J., Jun, H., et al.\ (2021). Evaluating large language models trained on code. \emph{arXiv:2107.03374 [cs.LG]}. \url{https://arxiv.org/abs/2107.03374}

\bibitem[Gao et al.(2023)]{gao2023pal} Gao, L., Madaan, A., Zhou, S., Alon, U., Liu, P., Yang, Y., Callan, J., \& Neubig, G.\ (2023). PAL: Program-aided language models. In \emph{Proceedings of the 40th International Conference on Machine Learning (ICML)}. \url{https://arxiv.org/abs/2211.10435}

\bibitem[Chen et al.(2023)]{chen2023pot} Chen, W., Ma, X., Wang, X., \& Cohen, W.\ W.\ (2023). Program of Thoughts prompting: Disentangling computation from reasoning for numerical reasoning tasks. \emph{Transactions on Machine Learning Research}. \url{https://arxiv.org/abs/2211.12588}

\bibitem[Yamin et al.(2026)]{yamin2026belief} Yamin, K., Tang, J., Cortes-Gomez, S., Sharma, A., Horvitz, E., \& Wilder, B.\ (2026). Do LLMs act like rational agents? Measuring belief coherence in probabilistic decision making. \emph{arXiv:2602.06286 [cs.AI]}. \url{https://arxiv.org/abs/2602.06286}

\end{thebibliography}
